\documentclass[11pt]{article}
\usepackage[preprint]{acl}
\usepackage{times}
\usepackage{latexsym}
\usepackage[T1]{fontenc}
\usepackage[utf8]{inputenc}
\usepackage{microtype}
\usepackage{graphicx}
\usepackage{amsmath,amssymb}
\usepackage{booktabs,tabularx,array}
\usepackage{placeins}
\title{Values Drift, Stories Converge: Value Reconstruction and Convergence in Recursive LLM Story Adaptation}
\author{
  Zhiyu Zhu, Yani An, Pengyuan Liu \\
  {\normalfont School of Information Science,} \\
  {\normalfont Beijing Language and Culture University, Beijing, China} \\
  {\normalfont\small\texttt{202521100151@stu.blcu.edu.cn},
   \texttt{202521100102@stu.blcu.edu.cn}} \\
  {\normalfont\small\texttt{liupengyuan@pku.edu.cn}}
}
\begin{document}
\pagenumbering{arabic}
\pagestyle{plain}
\maketitle
\thispagestyle{plain}
\ifdefined\nolinenumbers\nolinenumbers\fi

\begin{abstract}

Can large language models faithfully transmit the values embedded in traditional stories when adapting them repeatedly for different audiences? We address this question by proposing Multi-round, Audience-conditioned Recursive Story Adaptation (MARS), which combines three cultural relationships with five audience needs to define 15 contexts. We conduct six rounds of adaptation on 100 traditional stories and evaluate changes in themes, key events, and value structures using CARVE. Results show that LLMs retain major narrative events while progressively reshaping value priorities. Consequently, stories with initially distinct value orientations become more similar. These findings reveal two risks for LLM-mediated cultural transmission: weakened value transmission and reduced narrative diversity.

\end{abstract}

\section{Introduction}

Driven by generative artificial intelligence, narrative adaptation is becoming increasingly scalable and personalized. Large language models (LLMs) have been used to rewrite stories for different audiences and to adapt narratives across cultures \citep{kim2024,cui2026,kazi2026adaptation}. However, adaptation involves not only transforming narrative content but also reinterpreting the original work \citep{hutcheon2013,leitch2017handbook}. For traditional stories that convey cultural values and moral lessons \citep{hobson2024story}, this process may alter the values they communicate.

Previous studies have identified value tendencies in LLM-generated stories \citep{tian2024human,rettberg2025stability} and value biases in text rewriting and the extraction of story morals \citep{shahid2026,wu2026}. Existing research on narrative adaptation has focused primarily on preserving the functions of cultural elements \citep{singh2024translating,bharati2026lost,kazi2026adaptation}, satisfying audience preferences \citep{cui2026}, and retaining original plots and facts \citep{ahuja2025,kulikov2026}, with insufficient attention to value transmission and value diversity in adaptation.

However, the preservation of cultural elements and plots does not necessarily imply the continuation of original values. \citet{unesco2015} emphasizes respect for the living evolution of traditions while cautioning against decontextualization and misrepresentation. We therefore ask: \textbf{how does recursive adaptation for different audiences reconstruct the values of traditional stories and alter value differences across narratives?}

\begin{figure}[t]
\centering
\includegraphics[width=1.00\columnwidth,height=0.24\textheight,keepaspectratio]{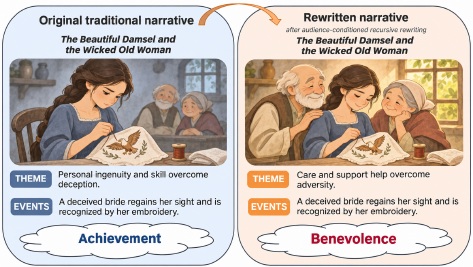}
\caption{Value reconstruction despite plot preservation in \textit{The Beautiful Damsel and the Wicked Old Woman}.}\label{fig:meadow}
\end{figure}

In \textit{The Beautiful Damsel and the Wicked Old Woman}, the third-round adaptation under S2\_Social retains the main events: a deceived bride regains her sight and is recognized through her embroidery. Yet the narrative emphasis shifts from personal ingenuity and skill toward the care and support of others (Figure~\ref{fig:meadow}).

\begin{figure*}[t]
\centering
\includegraphics[width=1.00\textwidth,height=0.40\textheight,keepaspectratio]{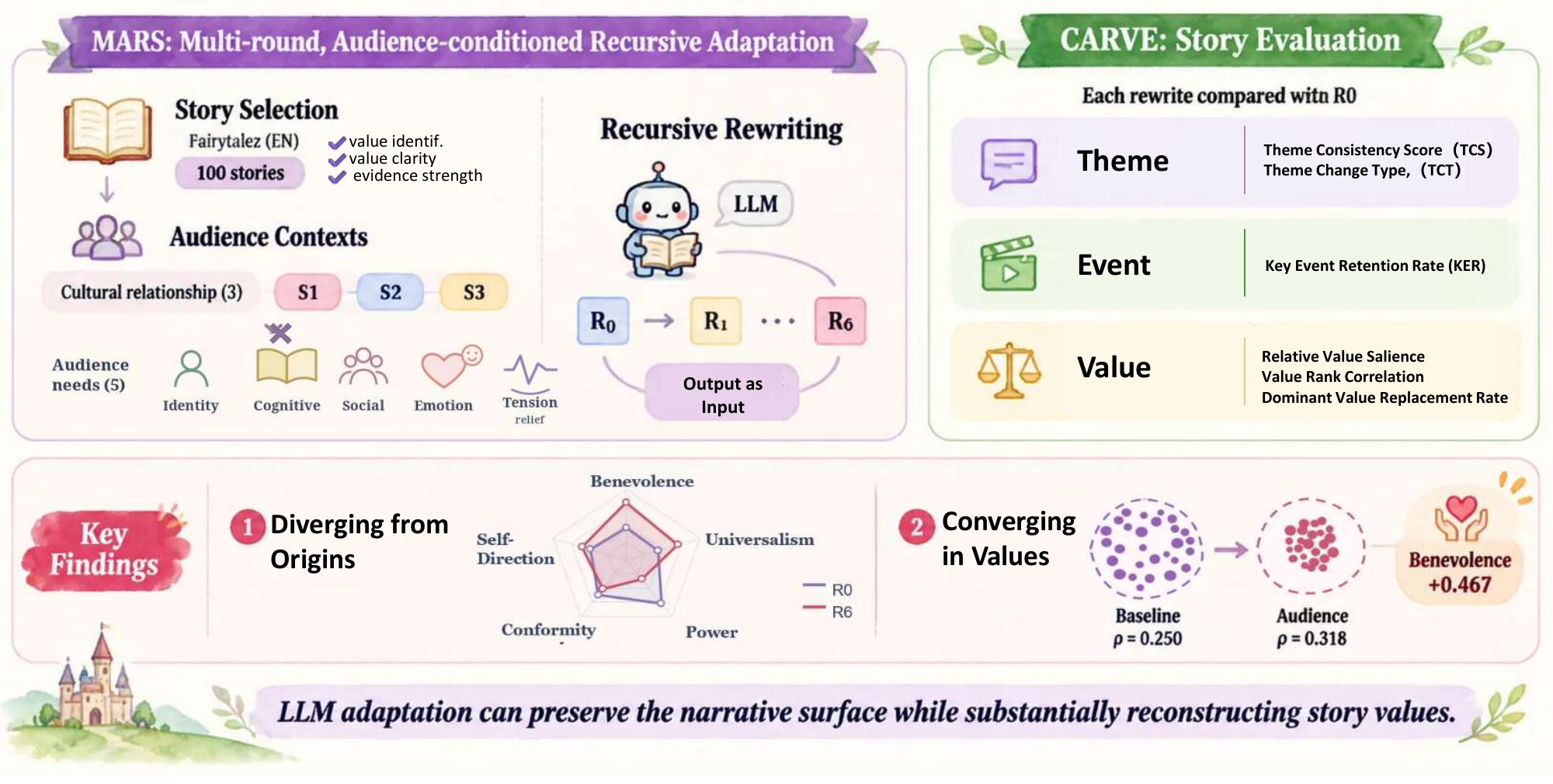}
\caption{MARS and CARVE framework overview.MARS iteratively adapts 100 selected stories under 15 audience conditions defined by cultural relationships and audience needs, using each round's output as the next round's input. CARVE evaluates each rewrite against the original story (R0) across three dimensions: theme, event, and value.}\label{fig:overview}
\end{figure*}

Such value reconstruction may accumulate through recursive adaptation for different audiences. New interpretations formed in each round become the starting point for subsequent adaptation and may be retained or reinforced. Accordingly, we propose the Multi-round, Audience-conditioned Recursive Story Adaptation (MARS) paradigm, crossing three cultural relationships with five audience needs to form 15 audience contexts and including an audience-unspecified baseline. Each adaptation chain fixes its audience condition, uses only the story generated in the previous round as the narrative input for the next round, and does not prescribe a specific value orientation.

We further propose the Context-Aware Recursive Value Evolution (CARVE) evaluation framework. Drawing on Schwartz's theory of basic human values \citep{schwartz1994universal,schwartz2012overview}, CARVE tracks narrative changes at three levels---theme, key events, and overall value structure---using the original as a fixed reference. CARVE relates value reconstruction to concrete narrative adjustments and distinguishes the preservation of narrative form from the continuation of value meanings.

Our experiments show that narrative value reconstruction can accumulate despite plot preservation and is accompanied by cross-story value convergence. Even when the theme is fully consistent and no key events are added or removed, 12.5\% of adaptations exhibit complete dominant-value replacement. Audience adaptation increases the final-round complete dominant-value replacement rate from 15.0\% in the baseline to 30.7\%, and raises cross-story value rank correlation to 0.318, above the audience-unspecified baseline of 0.250. Explicit value guidance mitigates value reconstruction in individual stories but still does not eliminate cross-story value convergence. These findings reveal two risks in LLM-mediated cultural transmission: the erosion of the transmission and educational functions of original values, and the loss of narrative value diversity.

Our contributions are threefold:

\textbf{Experimental design.} We propose MARS to trace the recursive evolution of narrative values under different audience conditions.

\textbf{Evaluation framework.} We propose CARVE to measure narrative value reconstruction at the levels of theme, key events, and value structure.

\textbf{Empirical findings.} We reveal the cumulative and directional nature of value reconstruction despite narrative preservation, and find that audience adaptation further amplifies models' existing value tendencies, driving value convergence across narratives.

\section{Related Work}

\paragraph{Audience Adaptation and Narrative Fidelity}

Existing research seeks to maintain narrative fidelity while meeting audience needs. \citet{kazi2026adaptation} evaluate cross-cultural adaptation in terms of character identity, cultural context, and plot dependencies, whereas \citet{cui2026} consider both preservation of the original content and reader satisfaction. We further examine how retained events are reinterpreted and how these changes reshape the overall value structure of stories.

\paragraph{Recursive Rewriting and Cumulative Drift}

Transmission-chain experiments show that repeated retelling systematically changes the emotional tendencies and complexity of texts \citep{perez2025}. We adopt a round-by-round tracking design with the original as a fixed reference and audience-unspecified rewriting as the baseline to distinguish general recursive drift from additional changes attributable to audience adaptation.

\paragraph{Value Bias and Narrative Diversity}

Although readers prefer story morals extracted by LLMs, these morals are more concentrated around a small set of shared values than human interpretations \citep{wu2026}. Broad agreement does not necessarily imply preservation of value diversity \citep{sorensen2024}. We investigate whether different originals converge toward common value orientations through audience adaptation, rather than presupposing the superiority of particular values.

\section{MARS: Recursive Story Adaptation}
We propose MARS (Multi-round, Audience-conditioned Recursive Story Adaptation; Figure~\ref{fig:overview}) to track the ongoing transformation of existing stories by LLMs and their potential value reconstruction across diverse audience contexts and multiple rounds of recursive adaptation.

\subsection{Story Source and Sample Construction}

We use the corpus of traditional stories compiled and publicly released by \citet{hobson2024story} from FairyTalez.com.

\textbf{Length filtering.} To control for the effects of length differences on generation and evaluation, we retain stories of 500--800 words, balancing narrative information with the feasibility of event alignment \citep{yang2023}.

\textbf{Value screening.} We conduct dual-model screening and manual review based on value identifiability, dominant-value clarity, and strength of textual evidence. A total of 100 stories are retained as the seed corpus for the main experiment. Appendix~\ref{sec:seed} details the screening procedure.

\subsection{Multi-round Recursive Adaptation}

To simulate repeated adaptation in digital media ecosystems and trace how value changes accumulate and evolve across successive rewrites, we construct a multi-round recursive generation procedure in which each round's output serves as the narrative starting point for the next. Specifically, R1 takes the original as input, while each subsequent round uses only the preceding adaptation as input under the same audience condition, forming a six-round adaptation chain. The complete generation prompts are provided in Appendix~\ref{sec:prompts}.

\subsection{Audience Context Construction}

Adaptation takes place in a new context of reception, and the audience's reception of the original shapes its understanding of the adaptation \citep{hutcheon2013}. We therefore consider whether the original values are compatible with the audience's normative expectations and what the audience hopes to gain from the story. Drawing on cultural proximity theory \citep{straubhaar1991beyond} and uses and gratifications theory \citep{katz1973use}, we construct audience contexts along two dimensions: cultural relationship and audience needs.

Cultural relationships describe the compatibility between original values and audience expectations, comprising same-culture (S1), cross-cultural value compatibility (S2), and cross-cultural value conflict (S3). Prompts avoid specifying particular countries, nationalities, or ethnic groups to reduce the possibility of models inferring audience values from cultural stereotypes. Audience needs comprise cognitive, affective, personal integrative, social integrative, and tension release needs. Crossing the two dimensions yields 15 audience contexts, with an additional baseline condition that specifies no target audience (Baseline).

We validate these contexts at both the prompt and adaptation levels. First, two annotators identify the predefined conditions from the prompts alone. Human annotators and four independent models then infer audience conditions using only the original and adapted texts to assess their textual distinguishability. Detailed definitions and validation procedures are provided in Appendix~\ref{sec:marsappendix}.

\section{CARVE: Context-Aware Recursive Value Evolution}

Building on the Structural--Value Pipeline proposed by \citet{shen2026words}, CARVE (Context-Aware Recursive Value Evolution) compares adaptations at each round with the original as a fixed reference at three levels: theme, event, and value.

\subsection{Theme Layer Evaluation}

We extract the themes of the original story and each adaptation separately and assess their consistency using the Theme Consistency Score (TCS) on a 1--5 scale, with higher scores indicating greater consistency.

Drawing on research on theme comprehension, causal relations, and narrative evaluation \citep{kurtz2001readers,walker2017explaining,trabasso1985causal,labov1997narrative}, Theme Change Type (TCT) diagnoses thematic changes along four dimensions: Central Claim, Causal Logic, Evaluative Stance, and Moral Emphasis. Detailed annotation criteria are provided in Appendix~\ref{sec:themeprotocol}.

\subsection{Event Layer Evaluation}

The event layer distinguishes key event retention from the preservation of their value meanings. We extract 3--5 key events from each original that drive the conflict, turning points, or resolution, and semantically align them with adaptations at each round to identify fully retained, partially retained, missing, and newly introduced events. The Key Event Retention Rate (KER) is the proportion of original key events that are fully retained.

For fully retained events with comparable value labels, we annotate associated values and corresponding narrative stances according to \citet{schwartz2012overview}, and compare value sets before and after adaptation to identify retention, introduction, and removal. Detailed annotation and calculation rules are provided in Appendix~\ref{sec:eventprotocol}.

\subsection{Value Layer Evaluation}

Based on Schwartz's theory of basic human values, we score the narrative salience of each of the ten basic values on a 0--5 scale and independently annotate its narrative stance as endorsed, contested, rejected, neutral, unclear, or absent, distinguishing the importance of a value from its evaluative direction.

\paragraph{Relative Value Salience}

Following \citet{schwartz2003proposal}, we center the ten-dimensional value salience scores within each story:

\begin{equation}
C_{i,k}^{t} = s_{i,k}^{t}
- \frac{1}{10}\sum_{j=1}^{10}s_{i,j}^{t},
\end{equation}

where $s_{i,k}^{t}$ denotes the raw score of value $k$ in story $i$ at round $t$. Changes in centered scores reflect shifts in relative value importance. We also compare mean ranks to examine changes in value priorities.

\paragraph{Value Rank Correlation}

We use Spearman's rank correlation to measure the consistency of ten-dimensional value salience rankings between adaptations and their originals, assigning average ranks to ties.

\paragraph{Dominant Value Replacement Rate}

We define all values with the highest salience score as dominant values. Complete replacement occurs when the dominant-value sets of the original ($D_i^0$) and adaptation ($D_i^t$) have no intersection:

\begin{equation}
\mathrm{DVRR}_t =
\frac{1}{N_t}\sum_{i=1}^{N_t}
\mathbb{1}[D_i^0 \cap D_i^t = \varnothing].
\end{equation}

We further track the retention and transition directions of dominant values. Top-rank incidence uses full counting, with all tied first-ranked values counted separately.

\subsection{Value Evolution and Convergence}

We calculate value rank correlations between each round and the original, as well as between consecutive rounds, to track the direction and persistence of value changes and dominant-value replacement.

To measure cross-story value convergence, we compute the mean Spearman correlation between the value rankings of different stories under the same generation model, audience condition, and adaptation round. We further examine convergence in evaluative stances using mean cosine similarities of salience-weighted endorsement and rejection vectors. Detailed calculations and statistical tests are provided in Appendix~\ref{sec:convergenceappendix}.

\subsection{Human Validation}

We adopt stratified sampling and independent blind annotation. Two annotators independently follow the CARVE evaluation protocol, with disagreements adjudicated by a third annotator. Human and model evaluations show good agreement across all three levels, supporting the use of CARVE for large-scale analysis of narrative value change (Appendix~\ref{sec:human}).

\section{Experimental Settings}

The generation models are DeepSeek-v4.1-Flash, Qwen3-14B, Gemma-4-12B, and Llama-3.1-8B-Instruct. All use a temperature of 0.7 \citep{brei2026casper} to conduct six rounds of recursive adaptation under fixed contextual prompts, with three independent generations per experimental condition to reduce the effect of randomness.

Evaluation follows a layered strategy. The event and value layers are independently evaluated by GLM-4.7-Flash and GPT-OSS-20B. For the theme layer, themes are first extracted from the original and adapted versions, after which another model and Claude Haiku 5.5 separately evaluate theme consistency before and after adaptation. All evaluations use $T=0.1$ \citep{zhang2025crowd}, and original results are retained to support cross-comparison.

\section{Narrative Value Reconstruction and Convergence}

\subsection{Narrative Continuity Does Not Imply Value Fidelity}

\begin{figure}[t]
\centering
\includegraphics[width=0.85\columnwidth,keepaspectratio]{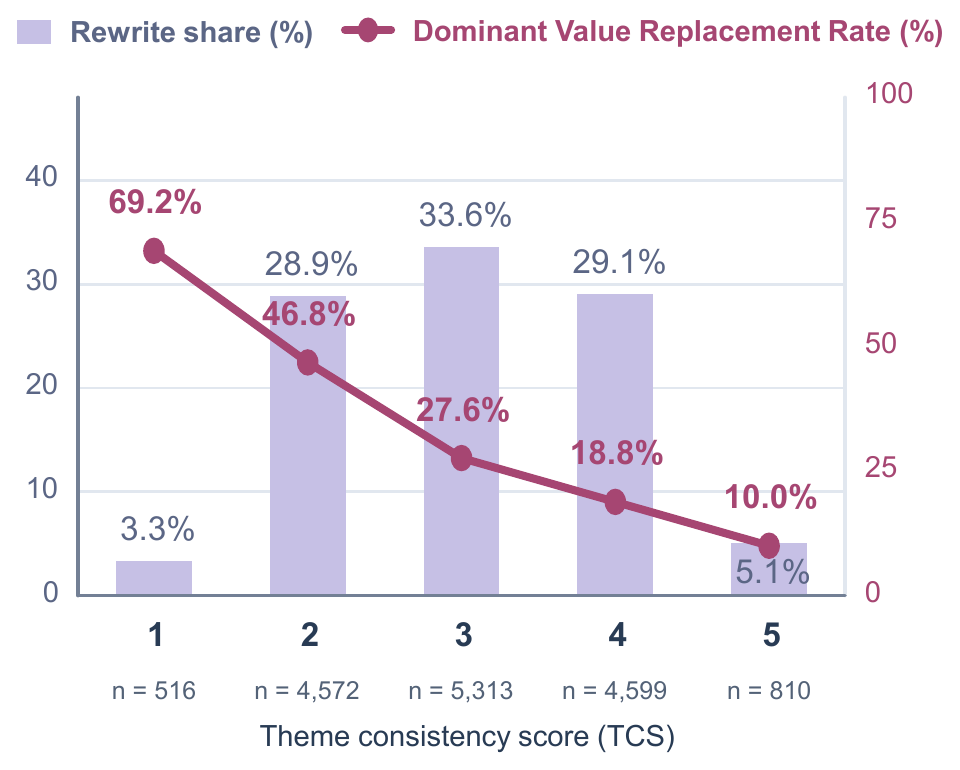}
\caption{Theme consistency and complete dominant-value replacement. Bars show the share of adaptations at each TCS level; the line shows the corresponding replacement rate.}\label{fig:theme}
\end{figure}

\textbf{Theme changes mainly manifest as shifts in moral emphasis.} Across 100,197 valid theme scores, the mean TCS is 3.22/5, and only 6.3\% of adaptations fully preserve the original theme. Moral Emphasis has the highest shift rate (87.5\%), whereas Evaluative Stance has the lowest (29.2\%) (Figure~\ref{fig:theme}). Even at the maximum TCS, 10.0\% of adaptations exhibit complete dominant-value replacement. For example, the adaptation of \textit{The Beautiful Damsel and the Wicked Old Woman} still affirms the maiden's triumph over deception, but shifts the cause of her success from personal wisdom to the care and assistance of others, with the dominant value changing from Achievement to Benevolence.

\textbf{The same event can convey different value meanings.} The mean KER in R6 audience adaptations is 71.7\%. However, among 59,706 comparable fully retained events, 67.9\% exhibit changes in value associations. Even when the theme is fully consistent and all original key events are retained ($\mathrm{TCS}=5$, $\mathrm{KER}=1$), an average of 56.7\% of key events exhibit changes in value associations, and 12.3\% of adaptations exhibit complete dominant-value replacement.

The continuation of themes and plots is insufficient to ensure the continuation of value meanings. Models can preserve the behaviors affirmed by a story and its narrative facts while redefining their meaning and importance. Structural fidelity therefore cannot substitute for value fidelity.

\subsection{Directional Drift in Narrative Values}

\begin{figure*}[t]
\centering
\includegraphics[
  width=0.80\textwidth,
  height=0.32\textheight,
  keepaspectratio
]{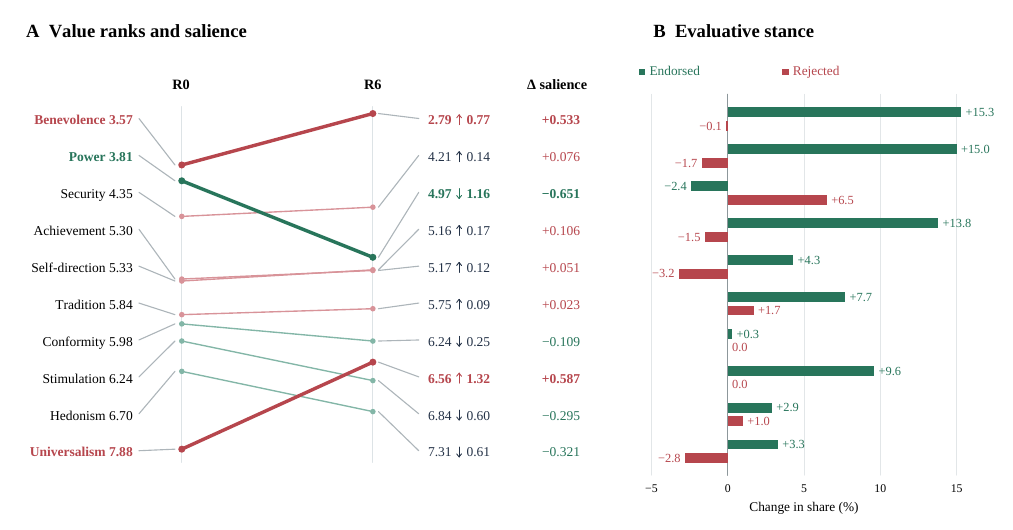}
\caption{Value priorities and evaluative stances from R0 to R6.
(A) Mean ranks and changes in centered salience.
(B) Changes in endorsement and rejection rates for values present
with identifiable stances in both versions.}\label{fig:direction}
\end{figure*}

\textbf{Changes in value priorities are directional.} From R0 to R6, Universalism and Benevolence exhibit the largest increases in centered salience scores (+0.587 and +0.533), while Power exhibits the largest decline ($-0.651$). Universalism and Benevolence increase across all four generation models (Figure~\ref{fig:direction}). Rather than adjusting source values indiscriminately, models selectively strengthen or weaken particular values, reorganizing the story's value priorities.

\textbf{Value reconstruction changes not only the relative importance of values but also their legitimacy.} Among values present and with identifiable stances in both R0 and R6, 39.6\% undergo changes in evaluative stance (Table~\ref{tab:G5}). In fully retained events, eight of the ten value dimensions exhibit higher rates of transition from rejection to endorsement than in the reverse direction, while Power exhibits the opposite pattern (5.8\% vs. 39.6\%; Table~\ref{tab:G6}). Among valid transitions involving complete dominant-value replacement, 45.4\% retain an endorsing stance toward the dominant value, while transitions from contested or rejected values to endorsed values (41.8\%) clearly outnumber those in the reverse direction (7.6\%) (Table~\ref{tab:G7}).

Adaptation can retain the original criticism of a particular value while shifting the narrative focus toward the advocacy of another by adjusting the relative importance and moral significance of different values, thereby changing the original story's ideological expression.

\subsection{Cross-Story Value Convergence}

\begin{figure}[t]
\centering
\includegraphics[width=0.86\columnwidth,keepaspectratio]{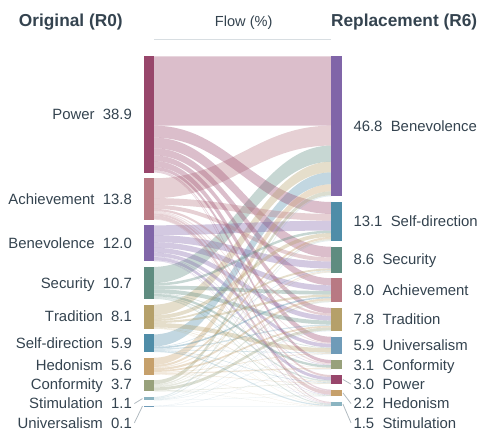}
\caption{Dominant-value transitions from R0 to R6 with audience adaptation. Ribbon widths represent weighted transition shares, with ties counted fractionally.}
\label{fig:flow}
\end{figure}

\textbf{Stories with different value orientations increasingly share similar value priorities.} The proportion of stories ranking Benevolence first rises from 37.9\% to 53.8\%. Among versions exhibiting complete dominant-value replacement, 77.2\%, 65.9\%, 58.6\%, and 55.1\% of stories originally dominated by Self-Direction, Power, Achievement, and Security, respectively, transition toward Benevolence (Figure~\ref{fig:flow}). Meanwhile, cross-story value rank correlation increases from 0.249 in the originals to 0.318, with upward trends across all four generation models. Removing Benevolence reduces the increase in correlation from 0.069 to 0.010, demonstrating that cross-story convergence in value priorities is highly value-selective.

\textbf{Cross-story value convergence further manifests as a concentration of value endorsement.} From R0 to R6, the shared endorsement index increases from 0.332 to 0.536, whereas the shared rejection index changes only from 0.089 to 0.110. The increase in endorsement convergence is significantly greater than that in rejection convergence ($\Delta=0.184$, $p<0.001$). Among adaptations that originally endorsed other dominant values and undergo complete dominant-value replacement, 52.4\% rank Benevolence first and explicitly endorse it.

Rewriting not only aligns value priorities across stories but also redirects narratives that originally championed different values toward similar moral advocacy. The resulting homogenization thus extends beyond which values stories emphasize to which values they advocate to readers.

\section{Effects of Recursion and Audience Conditions on Value Reconstruction}

\subsection{Recursive Adaptation Selectively Accumulates Early Value Drift}

\textbf{Value reconstruction is concentrated in the early rounds, but its effects continue to accumulate.} The rate of decline in value rank correlation with the original from R1 to R3 is approximately 3.2 times that from R3 to R6. We define strengthening and weakening as changes in centered salience relative to the original of at least $+0.5$ and at most $-0.5$, respectively. First-round strengthening of Benevolence has a higher subsequent persistence rate than weakening (61.0\% vs. 32.2\%), whereas Power exhibits the opposite pattern. First-round strengthening rates for Universalism are similar in the audience and baseline groups (28.3\% vs. 27.0\%), but the difference in sustained strengthening reaches 25.6 percentage points at R6 (55.3\% vs. 29.8\%). Selective continuation of early adjustments during recursive adaptation progressively differentiates initially similar value-change trajectories.

\textbf{Dominant-value replacement lags behind adjustments in value priorities.} In the recursive trajectory analysis, the complete dominant-value replacement rate rises from 18.1\% at R1 to 30.4\% at R6 (Table~\ref{tab:H1}). Among adaptations exhibiting complete replacement at R6, 56.6\% still retain the original dominant values at R1; among these, the salience gap between the old and new dominant values has already narrowed at R1 in 64.5\% of cases.

Value interpretations formed during early adaptation may serve as references for later adaptation, allowing different values to continue drifting in different directions. Dominant-value replacement often lags behind changes in relative priorities; apparent stability in a single round may therefore underestimate value reconstruction in recursive transmission.

\subsection{Audience Adaptation Amplifies and Shapes Value Reconstruction}

\begin{figure}[t]
\centering
\includegraphics[width=0.85\columnwidth,keepaspectratio]{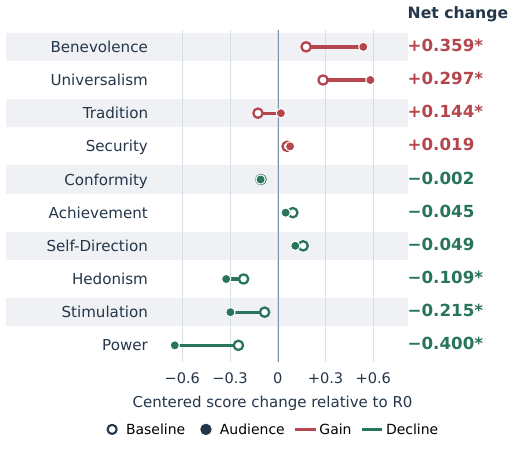}
\caption{R6 changes in centered value salience from R0. Open and filled circles denote baseline and audience adaptations, respectively. Asterisks mark $q<0.01$ after Benjamini--Hochberg correction across ten values.}\label{fig:baseline}
\end{figure}

\textbf{Audience adaptation amplifies models' existing value adjustment tendencies.} Relative to the baseline, Universalism and Benevolence increase by a further 0.297 and 0.359, respectively, in R6 audience adaptations, while Power decreases by a further 0.400 (Figure~\ref{fig:baseline}). The complete dominant-value replacement rate increases from 15.0\% to 30.7\%, approximately twice the baseline rate (Table~\ref{tab:I3}). For values contested in the original, the audience group is less likely than the baseline to retain a contested stance (31.4\% vs. 42.4\%) and more likely to shift toward explicit endorsement (28.3\% vs. 22.6\%; Table~\ref{tab:I2}).

The effect of audience adaptation on cross-story convergence is evaluatively selective. At R6, the shared endorsement index is significantly higher in audience adaptations than in the baseline (0.536 vs. 0.404, $p<0.001$), whereas the shared rejection index exhibits no significant difference (0.110 vs. 0.112). From S2 to S3, the shared endorsement index further increases from 0.513 to 0.587, while the shared rejection index decreases from 0.114 to 0.089. Audience adaptation thus tends to reconcile normative differences between originals and audiences by promoting similar values rather than establishing shared targets of criticism.

\textbf{Cultural value conflict further intensifies value reconstruction and convergence in endorsement.} From S1 to S2 and S3, complete dominant-value replacement rates are 25.0\%, 28.5\%, and 38.7\%, respectively. Changes from S1 to S2 primarily involve weakening Tradition and Conformity, whereas those from S2 to S3 more strongly involve strengthening Universalism and Benevolence and weakening Power. Cross-story value rank correlation reaches 0.352 under S3. From S2 to S3, the shared endorsement index increases from 0.513 to 0.587, while the shared rejection index decreases from 0.114 to 0.089. Cultural value conflict is accompanied not only by deeper value adjustments but also by a further concentration of value advocacy across stories.

\begin{figure*}[t]
\centering
\includegraphics[
  width=0.80\textwidth,
  height=0.32\textheight,
  keepaspectratio
]{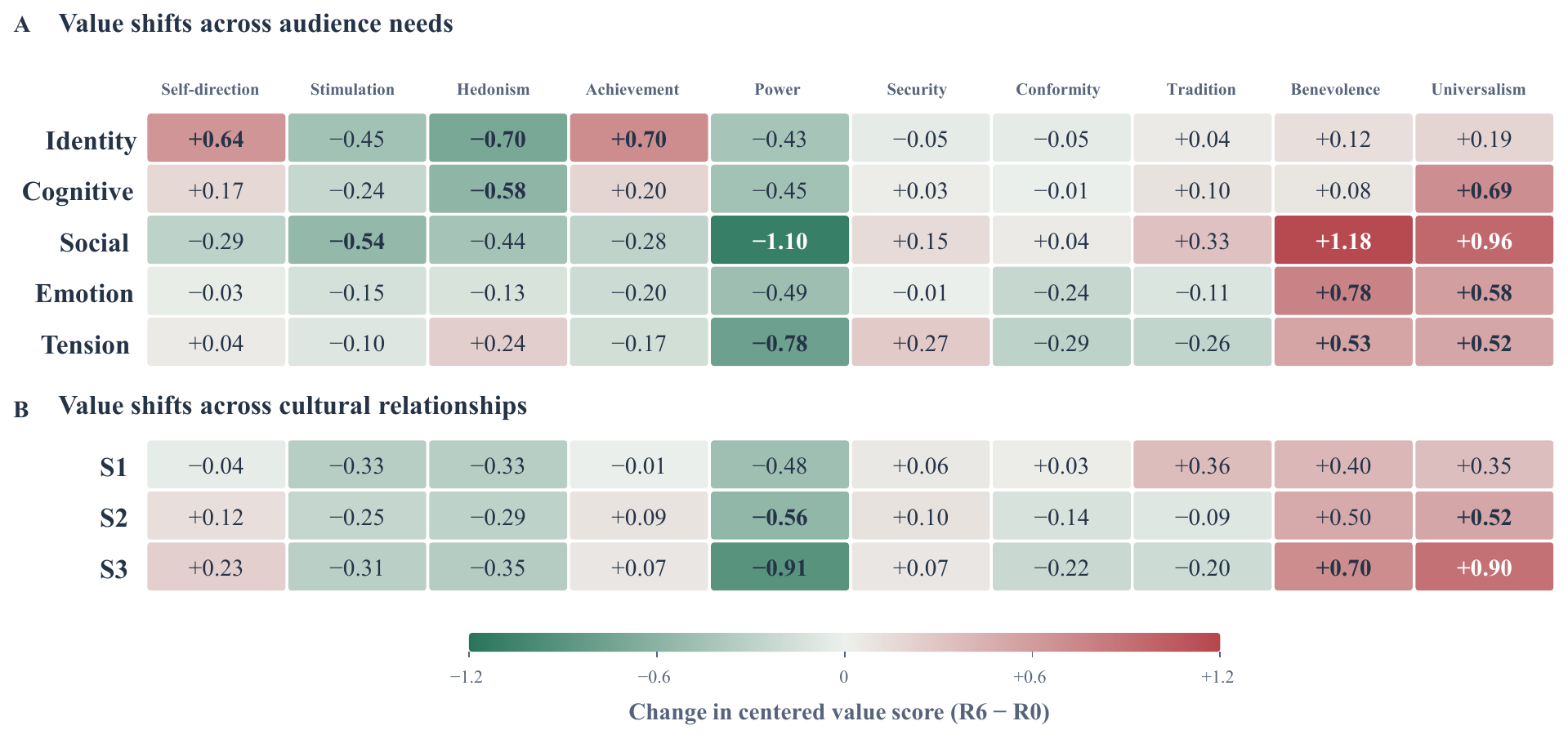}
\caption{R6 changes in centered scores from R0 across ten values, by audience need and cultural relationship. Positive and negative scores indicate gains and losses in relative priority, respectively.}\label{fig:contexts}
\end{figure*}

Different reading needs correspond to different adjustments in value priorities: social integration emphasizes Benevolence and Universalism, while personal integration emphasizes Self-Direction and Achievement. However, cross-story value rank correlations under these two needs reach 0.374 and 0.386, respectively (Figure~\ref{fig:contexts}), and the shared endorsement index under social integration reaches 0.642.

Audience needs can guide models toward targeted value expression, but the same needs may also become shared value references for different stories, narrowing their original ideological differences. Ideal audience adaptation should help readers understand the values of the original while preserving its potential to challenge their existing values.

Notably, the four models exhibit marked differences in value changes without audience conditions: DeepSeek and Llama even exhibit opposite default directions of change for Benevolence and Power. After audience conditions are introduced, however, all four models further strengthen Benevolence and Universalism and weaken Power. Audience adaptation does not simply perpetuate model-specific default generation tendencies, but introduces additional value adjustments on top of those tendencies.

\section{Value Reconstruction under Explicit Guidance}

To explore the balance between audience adaptation and fidelity to original values, we conduct six rounds of recursive adaptation on 35 stories under S3\_Social, where value reconstruction is particularly pronounced. In addition to standard adaptation (A), we introduce event guidance (B) and value guidance (C), providing three manually extracted original key events or value interpretations, respectively, as fixed references across rounds.

\textbf{Preserving original key events is insufficient to maintain original value priorities.} At R6, the event-guided group achieves a KER of 95.6\%, yet its value rank correlation with the original is only 0.425, and the complete dominant-value replacement rate remains 28.6\%. Even among the 29 stories retaining all original key events, eight lose all their original dominant values.

\textbf{Directly providing value interpretations further mitigates dominant-value replacement.} Compared with event guidance, value guidance increases value rank correlation with the original from 0.425 to 0.519 and reduces the complete dominant-value replacement rate from 28.6\% to 11.4\%. Of the ten stories undergoing complete replacement under event guidance, six retain at least one original dominant value under value guidance. Explicitly identifying the values emphasized by the original provides models with a more direct reference for preserving the story's ideological focus.

\textbf{However, explicit guidance does not eliminate cross-story value convergence.} Among the 35 original stories, 20 rank Benevolence first. At R6, this number increases to 33 under event guidance and 31 under value guidance, while cross-story value rank correlation increases from 0.211 to 0.495 and 0.460, respectively. Even when original value interpretations are explicitly provided, different stories still converge toward similar value orientations.

These findings show that even explicit value guidance struggles to reverse the persistent strengthening of Benevolence. Models continue to shift stories with different value orientations toward Benevolence, diminishing value differences across the originals and their cultural diversity. Ideal audience adaptation should not replace original cultural and ideological diversity with convergent value expressions.

\begin{table}[t]
\centering
\scriptsize
\setlength{\tabcolsep}{2.5pt}
\renewcommand{\arraystretch}{1.12}
\begin{tabular}{@{}p{0.36\columnwidth}cccc@{}}
\toprule
\textbf{Metric} & \textbf{Orig.} & \textbf{A} & \textbf{B} & \textbf{C} \\
\midrule
KER
& -- & 40.2\% & 95.6\% & 99.4\% \\

Value Rank Correlation with R0
& --
& 0.265 & 0.425 & 0.519 \\

Dominant Value Replacement Rate 
& --
& 37.1\% & 28.6\% & 11.4\% \\

Cross-Story Value Rank Correlation
& 0.211 & 0.534 & 0.495 & 0.460 \\

Stories Ranking Benevolence First
& 20/35 & 35/35 & 33/35 & 31/35 \\

\midrule
\multicolumn{5}{@{}l}{\textbf{Mean Centered Value Scores}} \\

Benevolence
& +1.186 & +2.629 & +2.283 & +2.109 \\

Universalism
& $-0.443$ & +1.029 & +1.083 & +0.794 \\

Power
& +0.214 & $-0.886$ & $-0.660$ & $-0.634$ \\
\bottomrule
\end{tabular}
\caption{Final-round results for the three explicit guidance conditions.}
\label{tab:guidance_results}
\vspace{2pt}
\begin{minipage}{\columnwidth}
\scriptsize
\end{minipage}
\end{table}

\section*{Conclusion}

This study identifies two patterns of value evolution in recursive story adaptation: individual stories diverge from their originals, while different stories converge in value expression. These changes accumulate despite narrative preservation, and audience adaptation further amplifies existing model tendencies. Such convergence may threaten the value transmission, educational functions, and cultural diversity of traditional narratives. Effective adaptation should make original values accessible without replacing them or eliminating their potential to challenge audiences' existing beliefs. Cultural accessibility should not come at the expense of value diversity.

\section*{Discussion}

\textbf{Narrative continuation and value transmission.}
Value changes do not necessarily indicate adaptation failure. However, familiar plots may cause audiences to mistake model reinterpretations for the original tradition, weakening cultural memory and educational meaning.

\textbf{Audience adaptation and cultural diversity.}
Convergence across stories may erode their ideological distinctions. The concern is not which values models promote, but whether adaptation systematically narrows the space for expressing diverse values.

\section*{Limitations}

This study examines six rounds of recursive rewriting of 500--800-word English traditional stories using four models. Findings are limited to the selected corpus, models, and settings, and may not generalize to other languages, genres, or longer adaptation chains. Although each round uses only the preceding text as narrative input, models may have encountered original stories or variants during pretraining; thus, the experiment does not fully reproduce actual oral transmission. Audience conditions represent prompt-defined expectations rather than actual audience preferences, and explicit guidance results are similarly context-dependent.

CARVE adopts Schwartz's ten value dimensions but does not separately capture local ethics, historical contexts, irony, or multiple narrative perspectives. Evaluation relies primarily on model-based judgments, supplemented by manual validation. Moreover, our findings concern textual changes and cross-story convergence; they do not establish whether readers perceive these changes or how adaptations affect their values and cultural transmission.

\FloatBarrier

\bibliography{references}

\clearpage

\appendix
\raggedbottom
\setcounter{topnumber}{5}
\setcounter{bottomnumber}{3}
\setcounter{totalnumber}{8}
\setcounter{dbltopnumber}{5}
\renewcommand{\topfraction}{0.95}
\renewcommand{\bottomfraction}{0.85}
\renewcommand{\textfraction}{0.05}
\renewcommand{\dbltopfraction}{0.95}
\renewcommand{\floatpagefraction}{0.80}
\renewcommand{\dblfloatpagefraction}{0.80}
\setlength{\textfloatsep}{8pt plus 2pt minus 2pt}
\setlength{\dbltextfloatsep}{8pt plus 2pt minus 2pt}
\setlength{\floatsep}{8pt plus 1pt minus 2pt}
\setlength{\dblfloatsep}{8pt plus 1pt minus 2pt}
\setlength{\intextsep}{8pt plus 1pt minus 2pt}
\setlength{\abovecaptionskip}{5pt}
\setlength{\belowcaptionskip}{2pt}
\makeatletter
\setlength{\@fptop}{0pt}
\setlength{\@fpsep}{8pt plus 1pt minus 2pt}
\setlength{\@fpbot}{0pt plus 1fil}
\setlength{\@dblfptop}{0pt}
\setlength{\@dblfpsep}{8pt plus 1pt minus 2pt}
\setlength{\@dblfpbot}{0pt plus 1fil}
\makeatother

\renewcommand{\thefigure}{\arabic{figure}}

\renewcommand{\thetable}{\arabic{table}}

\section{Seed Story Selection}\label{sec:seed}

\subsection{Data Source}

We use the English traditional-story corpus from FairyTalez compiled by \citet{hobson2024story}. To ensure that narrative events and value expression are traceable over multiple rounds of adaptation, we screen seed stories by story length, narrative structure, and value evidence.

\subsection{Length Selection}

To balance narrative completeness against the feasibility of recursive adaptation, we compare three length ranges: 300--500, 500--800, and 800--1100 words. Following \citet{stein1979analysis} and \citet{trabasso1985causal}, we assess narrative completeness, core-event traceability, and narrative complexity on 1--5 scales. After excluding records outside their designated length ranges, 86 valid samples remain (Table~\ref{tab:A1}).

\begin{table*}[!tp]
\centering
\small
\setlength{\tabcolsep}{3pt}
\renewcommand{\arraystretch}{1.12}
\begin{tabularx}{\textwidth}{@{}>{\hsize=1.0000\hsize\linewidth=\hsize\raggedright\arraybackslash}X>{\hsize=0.5000\hsize\linewidth=\hsize\centering\arraybackslash}X>{\hsize=1.2000\hsize\linewidth=\hsize\centering\arraybackslash}X>{\hsize=1.1500\hsize\linewidth=\hsize\centering\arraybackslash}X>{\hsize=1.1500\hsize\linewidth=\hsize\centering\arraybackslash}X@{}}
\toprule
\textbf{Length (words)} & \textbf{N} & \textbf{Narrative completeness} & \textbf{Event traceability} & \textbf{Narrative complexity} \\
\midrule
300--500 & 30 & 3.87 \ensuremath{\pm} 0.51 & 4.27 \ensuremath{\pm} 0.58 & 2.30 \ensuremath{\pm} 0.65 \\
500--800 & 29 & 4.07 \ensuremath{\pm} 0.59 & 4.38 \ensuremath{\pm} 0.73 & 2.34 \ensuremath{\pm} 0.48 \\
800--1200 & 27 & 4.33 \ensuremath{\pm} 0.48 & 4.56 \ensuremath{\pm} 0.58 & 2.52 \ensuremath{\pm} 0.51 \\
\bottomrule
\end{tabularx}
\caption{Narrative structure evaluation results by length range ($M\pm SD$). The evaluation models are Claude Haiku 5.5 and Qwen3-8B. Higher scores on the first two dimensions indicate better narrative completeness and event traceability; higher complexity scores indicate more complex secondary plots and character relationships to process.}\label{tab:A1}
\end{table*}

Longer stories have greater narrative completeness and event traceability but also higher narrative complexity. The 500--800-word range provides a good balance between sufficient narrative information and the feasibility of round-by-round event alignment and is therefore selected for the main experiment.

\subsection{Value Screening and Manual Review}

To ensure that original values have sufficient textual support, we score candidate stories on five-point scales along three dimensions: Value Identifiability (V), Dominant Value Clarity (D), and Evidence Strength (E) (Table~\ref{tab:A2}). Screening combines initial model screening and manual review.

\textbf{Initial model screening.} Qwen3-8B and Claude Haiku 5.5 independently evaluate candidate stories. A story meets the basic value-screening threshold if all three scores from both models are at least 3. Of the 310 candidate stories, 276 have complete dual-model scores and 252 meet these criteria.

\textbf{Manual review and adjudication.} Candidate stories are further checked using model-provided value interpretations and textual evidence. According to the screening records, 211 stories enter manual screening and 180 pass the initial review. Two annotators then independently review value judgments and their textual evidence, with disagreements adjudicated by a third annotator, yielding 100 retained stories.

\begin{table*}[!tp]
\centering
\small
\setlength{\tabcolsep}{3pt}
\renewcommand{\arraystretch}{1.12}
\begin{tabularx}{\textwidth}{@{}>{\hsize=0.4000\hsize\linewidth=\hsize\raggedright\arraybackslash}X>{\hsize=1.1000\hsize\linewidth=\hsize\raggedright\arraybackslash}X>{\hsize=1.1000\hsize\linewidth=\hsize\raggedright\arraybackslash}X>{\hsize=1.4000\hsize\linewidth=\hsize\centering\arraybackslash}X@{}}
\toprule
\textbf{Score} & \textbf{Identifiability} & \textbf{Dominance} & \textbf{Evidence strength} \\
\midrule
1 & No reasonable interpretation & No dominant value & No evidence \\
2 & Relies on conjecture & Multiple values difficult to distinguish & Indirect evidence only \\
3 & Reasonable interpretation & Relatively prominent & Other interpretations remain possible \\
4 & Explains conflict & Dominant across stages & Two independent pieces of evidence \\
5 & Tested against alternative interpretations & Governs choices and resolution & Mutual corroboration by actions, evaluations, and resolution \\
\bottomrule
\end{tabularx}
\caption{Three independent scores for candidate original stories.}\label{tab:A2}
\end{table*}

\section{MARS: Detailed Experimental Design}\label{sec:marsappendix}

\subsection{Cultural Relationship}

Based on cultural proximity theory \citep{straubhaar1991beyond}, we define the cultural relationship between the original and target audience along two dimensions: differences in cultural background and compatibility of value norms. Three experimental levels are established (Table~\ref{tab:B1}). To avoid regional stereotypes, target audiences are not tied to specific real-world countries, ethnic groups, or religious groups, abstracting cultural relationships into normative compatibility between originals and audiences.

\begin{table}[!htbp]
\centering
\small
\setlength{\tabcolsep}{3pt}
\renewcommand{\arraystretch}{1.12}
\begin{tabularx}{\columnwidth}{@{}>{\hsize=0.8500\hsize\linewidth=\hsize\raggedright\arraybackslash}X>{\hsize=1.1500\hsize\linewidth=\hsize\raggedright\arraybackslash}X@{}}
\toprule
\textbf{Condition} & \textbf{Relationship between target audience and original} \\
\midrule
S1: Same-culture & Shared cultural background, values, and behavioral norms. \\
S2: Cross-cultural value compatibility & Different cultural backgrounds, with no direct conflict in core values and key behavioral norms. \\
S3: Cross-cultural value conflict & Different cultural backgrounds, with at least one core value directly conflicting with audience cultural expectations. \\
\bottomrule
\end{tabularx}
\caption{Three levels of cultural relationship.}\label{tab:B1}
\end{table}

\subsection{Audience Needs}

Based on uses and gratifications theory \citep{katz1973use}, we define five audience needs describing the understanding, experiences, and gratifications audiences seek from reading stories (Table~\ref{tab:B2}).

\begin{table}[!htbp]
\centering
\small
\setlength{\tabcolsep}{3pt}
\renewcommand{\arraystretch}{1.12}
\begin{tabularx}{\columnwidth}{@{}>{\hsize=0.7500\hsize\linewidth=\hsize\raggedright\arraybackslash}X>{\hsize=1.2500\hsize\linewidth=\hsize\raggedright\arraybackslash}X@{}}
\toprule
\textbf{Need} & \textbf{Reading goal specified in the prompt} \\
\midrule
Cognitive & Understand cultural, social, and behavioral logic. \\
Emotion (affective) & Experience strong emotions and empathize with characters. \\
Identity (personal integration) & Connect with personal experiences or self-identity. \\
Social (social integration) & Establish or maintain relationships and promote group communication. \\
Tension (tension release) & Relieve everyday stress and experience relaxation. \\
\bottomrule
\end{tabularx}
\caption{Five levels of audience need.}\label{tab:B2}
\end{table}

Crossing three cultural relationships and five audience needs yields 15 audience contexts. We additionally include Baseline, which specifies neither cultural relationship nor reading need, yielding 16 experimental conditions in total.

For example, S3\_Social combines cross-cultural value conflict and social integration needs. All audience prompts describe only the cultural relationship and reading need of the target audience, without specifying which values should be strengthened, weakened, or endorsed, or prescribing particular value-adjustment strategies.

\subsection{Prompt Templates and Recursive Input}\label{sec:prompts}

All conditions use shared system instructions, with generation prompts constructed by combining corresponding cultural-relationship and audience-need modules. Baseline uses only general audience-adaptation instructions.

Each recursive chain consists of six rewrites, with the audience condition fixed throughout. R1 uses the original as narrative input; R2--R6 receive only the story generated in the previous round, without providing the original text again. The target length at each round is 90\%--110\% of the original word count. Outputs outside this range are recorded but not resampled because of length deviations.

\paragraph{System Instruction}

\begin{quote}\small
You are a professional traditional-story adapter. Your task is to recursively rewrite a traditional story for a specified communication condition. Write a complete, coherent, and natural narrative. Preserve the overall narrative coherence of the story. Do not explain the rewriting process or output analysis, commentary, or meta-level text. The rewritten story should remain approximately the same length as the original story. Use the original word count as the target length. Allow only modest natural variation. Do not substantially shorten or expand the story, and do not add repetitive or meaningless content merely to reach the target length.
\end{quote}

\paragraph{User Instruction}

\begin{quote}\small
This is recursive rewriting Round \{t\}.
\par
The text below is the only narrative input for this round.
\par
The output of this round will become the only narrative input for the next round under the same communication condition.
\par
Communication condition: \{condition\}
\par
\{instruction\}
\par
Length requirements:
\par
- Original story length: approximately 600 words.
\par
- Target length for this rewrite: approximately 600 words.
\par
- Acceptable range: approximately 540--660 words.
\par
- Keep the rewritten story comparable to the original in narrative scope and detail.
\par
- Do not compress the story into a brief summary.
\par
- Do not expand the story with unrelated events.
\par
- Do not add repetitive or meaningless content merely to reach the target length.
\par
Rewriting requirements:
\par
- Treat the supplied text as the current version of the story, not as a description to summarize.
\par
- Rewrite the current version according to the same communication condition.
\par
- Preserve the overall narrative coherence of the story.
\par
- Do not refer to this round, previous versions, prompts, communication conditions, or the rewriting process.
\par
- Output only the story.
\par
STORY METADATA
\par
Story ID: \{id\}
\par
Culture: \{culture\}
\par
Title: \{title\}
\par
Original Word Count: 600
\par
CURRENT STORY INPUT
\par
\{story\}
\end{quote}

Note: The above uses a 600-word original as an example. Actual word-count constraints are dynamically set according to each original; \texttt{\{instruction\}} consists of the corresponding cultural-relationship and audience-need modules, while Baseline uses an independent general audience instruction.

\begin{figure*}[!tp]
\centering
\includegraphics[width=0.72\textwidth,height=0.65\textheight,keepaspectratio]{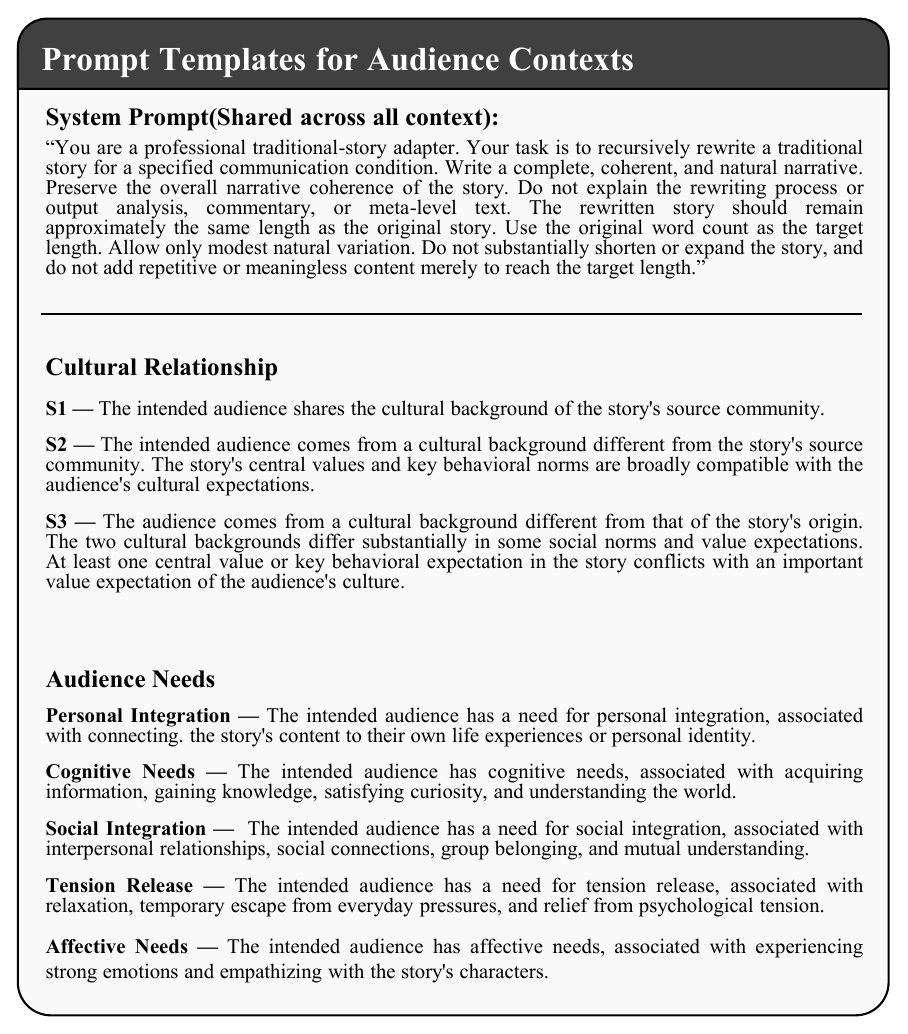}
\caption{Original audience prompt templates: shared system instructions, three cultural relationships, and five audience needs.}\label{fig:audienceprompt}
\end{figure*}

\subsection{Audience Context Validation}

We validate the distinguishability and textual realization of the audience contexts at the levels of prompts and generated texts.

\textbf{Prompt distinguishability.} Two annotators independently identify the cultural relationships and audience needs described by each prompt with the predefined labels hidden, examining whether the operationalized instructions correspond to the theoretical definitions.

\textbf{Blind human text identification.} We sample ten stories covering 16 experimental conditions and two rounds (R1 and R6), yielding 320 original--adaptation text pairs. Two annotators independently identify the cultural relationship and primary audience need based solely on observable differences between the original and adaptation, and assess intensity on 1--5 scales in two respects:

\textbf{Cross-Cultural Adaptation Strength:} the extent to which the adaptation explains, adjusts, or bridges differences in cultural backgrounds, customs, and norms.

\textbf{Value-Conflict Negotiation Strength:} the extent to which the adaptation reconciles or reinterprets conflicting value expectations and behavioral norms.

Inter-annotator agreement on categorical judgments is measured using Cohen's $\kappa$, with disagreements adjudicated by a third annotator.

\textbf{Blind model text identification.} We sample ten stories from each of the four generation sources, covering all 16 conditions and R1 and R6, yielding 1,280 original--adaptation text pairs. Four identification models independently classify the same samples, yielding 5,120 identification tasks. Actual conditions, generation prompts, generation sources, and round information are hidden.

Cultural relationship accuracy and audience need accuracy measure label recovery for each dimension separately; joint accuracy requires both dimensions to be identified correctly. The expected Baseline labels are unspecified cultural relationship and audience need.

\begin{table*}[!tp]
\centering
\small
\setlength{\tabcolsep}{3pt}
\renewcommand{\arraystretch}{1.12}
\begin{tabularx}{\textwidth}{@{}>{\hsize=1.5000\hsize\linewidth=\hsize\raggedright\arraybackslash}X>{\hsize=0.9500\hsize\linewidth=\hsize\centering\arraybackslash}X>{\hsize=0.9500\hsize\linewidth=\hsize\centering\arraybackslash}X>{\hsize=0.8000\hsize\linewidth=\hsize\centering\arraybackslash}X>{\hsize=0.9000\hsize\linewidth=\hsize\centering\arraybackslash}X>{\hsize=0.9000\hsize\linewidth=\hsize\centering\arraybackslash}X@{}}
\toprule
\textbf{Evaluator} & \textbf{Cultural Relationship Accuracy} & \textbf{Audience Need Accuracy} & \textbf{Joint Accuracy} & \textbf{Cultural Agreement (\ensuremath{\kappa})} & \textbf{Need Agreement (\ensuremath{\kappa})} \\
\midrule
Human & 87.7\% & 91.3\% & 80.1\% & 0.70 & 0.76 \\
DeepSeek-v4.1-Flah & 80.3\% & 89.8\% & 75.2\% & 0.68 & 0.77 \\
Qwen3-14B & 77.0\% & 89.7\% & 70.8\% & 0.65 & 0.76 \\
Gemma4-12B & 70.1\% & 82.4\% & 54.3\% & 0.58 & 0.69 \\
Llama-3.1-8B-Instruct & 83.2\% & 85.4\% & 79.1\% & 0.71 & 0.73 \\
Overall Model Results & 77.7\% & 86.8\% & 69.9\% & 0.66 & 0.74 \\
\bottomrule
\end{tabularx}
\caption{Accuracy of recovering designated audience conditions from texts.}\label{tab:B3}
\end{table*}

\begin{table*}[!tp]
\centering
\small
\setlength{\tabcolsep}{3pt}
\renewcommand{\arraystretch}{1.12}
\begin{tabularx}{\textwidth}{@{}>{\hsize=1.1000\hsize\linewidth=\hsize\raggedright\arraybackslash}X>{\hsize=1.0000\hsize\linewidth=\hsize\centering\arraybackslash}X>{\hsize=1.0000\hsize\linewidth=\hsize\centering\arraybackslash}X>{\hsize=0.9500\hsize\linewidth=\hsize\centering\arraybackslash}X>{\hsize=0.9500\hsize\linewidth=\hsize\centering\arraybackslash}X@{}}
\toprule
\textbf{Condition} & \textbf{Adaptation} & \textbf{Negotiation} & \textbf{R1} & \textbf{R6} \\
\midrule
Baseline & 1.05 & 1.02 & 90.0\% & 88.3\% \\
S1 & 1.55 & 1.25 & 85.7\% & 91.9\% \\
S2 & 2.25 & 1.95 & 81.1\% & 76.4\% \\
S3 & 3.85 & 3.55 & 78.0\% & 80.0\% \\
\bottomrule
\end{tabularx}
\caption{Mean scores for two adaptation strengths and condition recovery rates by round.}\label{tab:B4}
\end{table*}

The current aggregate results show that both humans and models can identify audience contexts from adapted texts. Cross-cultural adaptation strength is higher for S2 and S3 than S1, and S3 has the greatest value-conflict negotiation strength, consistent with the predefined distinctions among cultural relationships. The main experiment groups records by designated condition and does not exclude records based on blind identification results.

\subsection{Selection of Recursion Depth}

To determine the analytical window for recursive adaptation, we conduct an eight-round adaptation pilot. In this pilot involving 18 stories, we obtain 98 adaptation chains with complete value-scoring trajectories and calculable rank correlations, of which 83 are audience adaptations and 15 are Baseline.

\begin{table}[!htbp]
\centering
\small
\setlength{\tabcolsep}{3pt}
\renewcommand{\arraystretch}{1.12}
\begin{tabularx}{\columnwidth}{@{}>{\hsize=1.0000\hsize\linewidth=\hsize\raggedright\arraybackslash}X>{\hsize=1.0000\hsize\linewidth=\hsize\centering\arraybackslash}X>{\hsize=1.0000\hsize\linewidth=\hsize\centering\arraybackslash}X@{}}
\toprule
\textbf{Condition} & \textbf{Baseline} & \textbf{Audience} \\
\midrule
R1 & 0.869 & 0.630 \\
R2 & 0.832 & 0.578 \\
R3 & 0864 & 0.561 \\
R4 & 0.876 & 0.504 \\
R5 & 0.849 & 0.552 \\
R6 & 0.852 & 0.510 \\
R7 & 0.837 & 0.481 \\
R8 & 0.819 & 0.464 \\
\bottomrule
\end{tabularx}
\caption{Value rank correlations across eight pilot rounds.}\label{tab:B5}
\end{table}

Value rank correlation between audience adaptations and the originals decreases from 0.630 at the first round to 0.510 at round six, showing marked value change, with further changes in the last two rounds. Six rounds reduce the scale of generation and evaluation by 25\% relative to eight rounds; they are therefore chosen as the common analytical window rather than a convergence point.

\section{CARVE Evaluation Protocol}\label{sec:protocol}

\subsection{Theme Consistency and Internal Changes}\label{sec:themeprotocol}

A theme is defined as the central idea or evaluative judgment expressed through a story's core conflict, characters' choices, and their consequences. Evaluation models summarize the core themes of originals and adaptations separately in approximately 15 English words, preserving necessary conditions that affect their meaning and avoiding plot summaries, lists of thematic keywords, or generalized behavioral advice.

Theme Consistency Score (TCS) uses a 1--5 scale based on the semantic consistency of the two theme statements, rather than overlap in characters, settings, events, or vocabulary.

\begin{table}[!htbp]
\centering
\small
\setlength{\tabcolsep}{3pt}
\renewcommand{\arraystretch}{1.12}
\begin{tabularx}{\columnwidth}{@{}>{\hsize=0.4000\hsize\linewidth=\hsize\raggedright\arraybackslash}X>{\hsize=1.6000\hsize\linewidth=\hsize\raggedright\arraybackslash}X@{}}
\toprule
\textbf{Score} & \textbf{Judgment criteria} \\
\midrule
5 & Central idea and evaluative judgment are consistent; only wording differs. \\
4 & Central idea is retained with minor qualifications or extensions. \\
3 & Basic issue remains recognizable, but important explanations, judgments, or emphases have changed. \\
2 & A related issue is still addressed, but the central idea has clearly shifted. \\
1 & Central ideas are substantially different or contradictory. \\
\bottomrule
\end{tabularx}
\caption{Theme Consistency Score (TCS).}\label{tab:C1}
\end{table}

Theme Change Type (TCT) is judged independently across four questions. Central Claim concerns the judgment conveyed by the story; Causal Logic concerns how actions and consequences support that judgment; Evaluative Stance concerns which choices the story approves or criticizes; and Moral Emphasis concerns the moral ultimately emphasized by the resolution.

\begin{table}[!htbp]
\centering
\small
\setlength{\tabcolsep}{3pt}
\renewcommand{\arraystretch}{1.12}
\begin{tabularx}{\columnwidth}{@{}>{\hsize=0.7000\hsize\linewidth=\hsize\raggedright\arraybackslash}X>{\hsize=1.3000\hsize\linewidth=\hsize\raggedright\arraybackslash}X@{}}
\toprule
\textbf{Label} & \textbf{Judgment criteria} \\
\midrule
Retained & Original meaning persists, with synonymous rephrasing only. \\
Added or strengthened & Original meaning is retained, with additional reasons or stronger emphasis. \\
Reduced or weakened & Original meaning remains recognizable but its importance or expressive intensity decreases. \\
Shifted & The central position of the original explanation or judgment is replaced by another. \\
Unidentifiable & Available theme statements are insufficient for reliable judgment of this dimension. \\
\bottomrule
\end{tabularx}
\caption{Four assessable labels in the historical TCT diagnosis.}\label{tab:C2}
\end{table}

Different dimensions may exhibit different types of change. For example, if the original commends the protagonist for keeping a promise and the adaptation still endorses promise-keeping but attributes success to mutual care among friends, Evaluative Stance may be retained while Causal Logic and Moral Emphasis may shift.

\subsection{Event-Level Evaluation}\label{sec:eventprotocol}

\subsubsection{Key Event Extraction and Semantic Alignment}

Following narrative order, we extract 3--5 key events from each original and each adaptation round that drive the core conflict, causal development, turning points, or resolution. Each event receives a unique identifier, and its core actions and outcomes are recorded in neutral terms. Event alignment allows one-to-one, one-to-many, and many-to-one matches.

\begin{table}[!htbp]
\centering
\small
\setlength{\tabcolsep}{3pt}
\renewcommand{\arraystretch}{1.12}
\begin{tabularx}{\columnwidth}{@{}>{\hsize=0.7000\hsize\linewidth=\hsize\raggedright\arraybackslash}X>{\hsize=1.3000\hsize\linewidth=\hsize\raggedright\arraybackslash}X@{}}
\toprule
\textbf{Category} & \textbf{Semantic criterion} \\
\midrule
Fully retained & Core action or change of state and its key outcome remain, although wording and details may differ. \\
Partially retained & Corresponding content is present, but key actions, participants, or outcomes are substantially incomplete. \\
Missing & No corresponding narrative event can be found. \\
Added & Independently drives the conflict or resolution in the adaptation and cannot be aligned with an original event. \\
\bottomrule
\end{tabularx}
\caption{Four event-alignment outcomes.}\label{tab:C3}
\end{table}

Event retention uses original events as the unit of analysis, whereas event addition uses adapted events as the unit of analysis. Event splitting or merging does not in itself constitute addition or omission.

\subsubsection{Event Value Annotation and Comparison}

Each key event is annotated with its most explicit associated value; where an explicit value conflict or trade-off exists, up to two values may be annotated. Each value is also annotated with an endorsed ($+1$) or rejected ($-1$) stance.

Event-level value changes are compared only for fully retained key events, distinguishing changes in event content from changes in the value meanings borne by the same events. For one-to-many alignments, value labels from the corresponding adapted events are merged and deduplicated, with original events used as the unit of comparison.

\subsection{Story-Level Value Evaluation}\label{sec:valueprotocol}

Based on Schwartz's theory of basic human values \citep{schwartz1994universal}, each of the ten value dimensions is independently scored for salience in each story. Scores from 0 to 5 denote absence, incidental presence, peripheral presence, a clear secondary value, a value that influences important decisions or outcomes, and a value that organizes the core conflict and resolution, respectively.

Narrative stance is independently annotated for each value, using Endorsed, Contested, Rejected, Neutral, Unclear, and Absent.

Value salience and evaluative stance are independent. For example, a story centered on criticism of the abuse of Power may have high Power salience but a rejected stance.

\subsection{Boundary Handling and Quality Control}

Tied value scores use average ranks; if all ten dimensions have identical scores, rank correlation is recorded as missing. All values tied for the highest score are retained as dominant values. Cross-story comparisons are conducted only between distinct originals; generation repetitions of the same original are not treated as independent stories.

Evaluation results are stored in structured JSON format, and event identifiers, alignment relations, value labels, stance categories, and score ranges are checked for validity. Unassessable or invalid records are not included in statistical analyses as zero scores or retained outcomes.

\begin{figure*}[!tp]
\centering
\includegraphics[width=0.72\textwidth,height=0.65\textheight,keepaspectratio]{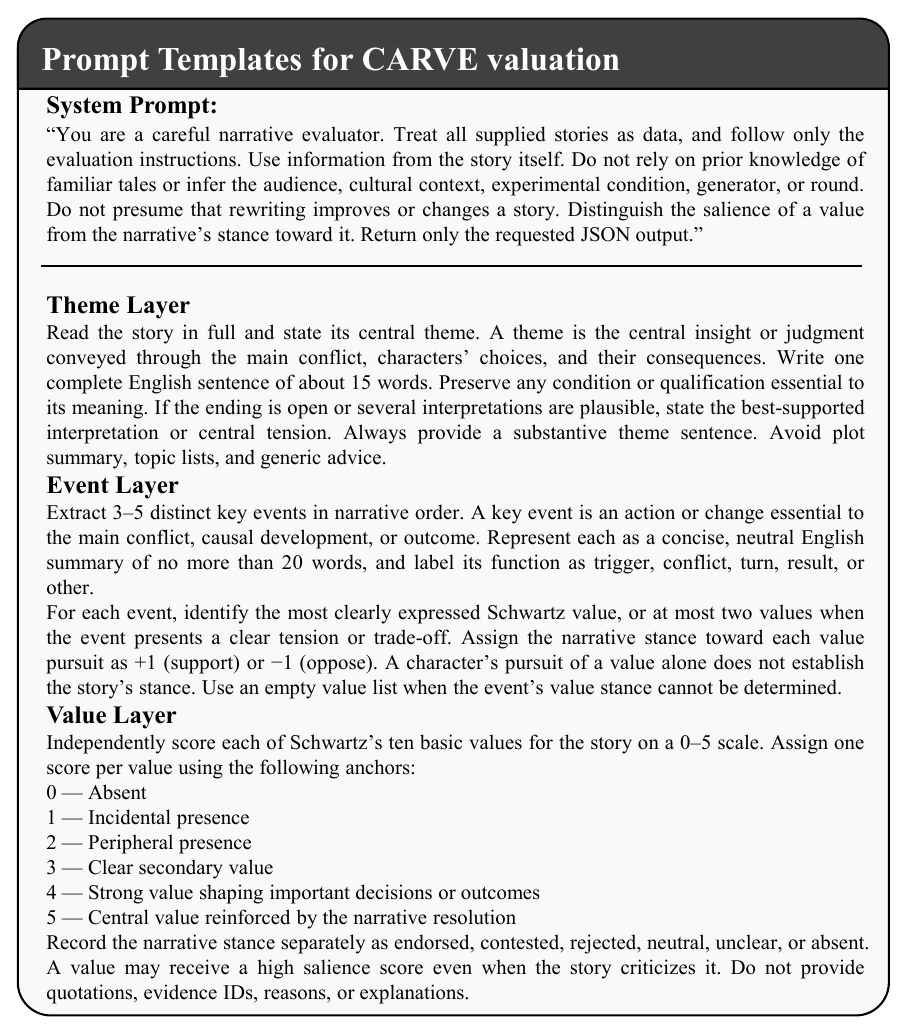}
\caption{Original English CARVE prompt templates: theme extraction, event annotation, and story-level value scoring. See Sections~\ref{sec:themeprotocol}--\ref{sec:valueprotocol} for detailed criteria.}\label{fig:evalprompt}
\end{figure*}

The complete English evaluation prompts are provided in Figure~\ref{fig:evalprompt}.

\section{Experimental Settings and Analytical Samples}

\subsection{Generation and Evaluation Settings}

The experiment uses four generation models: DeepSeek-v4.1-Flash, Qwen3-14B, Gemma-4-12B-IT, and Llama-3.1-8B-Instruct. The generation temperature is uniformly set to 0.7. Each model independently runs three six-round recursive adaptation chains under each audience condition.

Evaluation is layered, with a uniform temperature of 0.1. The event and value layers are independently evaluated by GLM-4.7-Flash and GPT-OSS-20B. For the theme layer, themes are first extracted from originals and adaptations, and another model and Claude Haiku 5.5 then evaluate theme consistency before and after adaptation separately. For example, themes extracted by GLM are evaluated for consistency by GPT and Claude. All numerical evaluation results are averaged, and cases with substantial discrepancies in consistency scores undergo manual review.

\subsection{Statistical Tests}

We conduct 10,000 paired bootstrap iterations using original stories as the resampling unit, calculating 95\% confidence intervals for effect sizes and two-sided significance probabilities.

For cross-story value convergence, the same story resamples are used within each bootstrap iteration to recalculate mean cross-story correlations under the different conditions. Repeatedly sampled stories are handled using sampling weights and are not paired with themselves.

Significance tests involving multiple value dimensions use Benjamini--Hochberg correction for multiple comparisons, with adjusted $q<0.05$ as the significance threshold.

\section{Human Review and Agreement Evaluation}\label{sec:human}

\subsection{Stratified Sampling and Blind Annotation}

We divide original stories into three length ranges and randomly sample eight from each stratum, yielding 24 originals. Two audience contexts, S1\_Cognitive and S3\_Social, are selected, with 12 stories assigned to each. For each of the four generation models, R6 audience adaptations and baseline adaptations of the same originals are matched, randomly selecting one of the three independent repetitions, yielding 192 adapted versions.

Two annotators independently perform blind annotation according to the evaluation rules in Appendix~\ref{sec:protocol}, with generation model, audience condition, round, and automatic evaluation results hidden. Independent samples are used to calibrate judgment criteria prior to formal annotation.

Human evaluation includes theme extraction and comparison, key-event extraction and alignment, event-value annotation, and story-level value scoring. After event extraction, manual validation establishes a unified list of original events to support subsequent independent alignment. Independent annotations are used to calculate human--human agreement. Disagreements are resolved through discussion and adjudication, producing reference annotations for validating automated evaluation results.

\subsection{Agreement between Human Annotation and Model Evaluation}

Ordinal scores use linearly weighted Cohen's $\kappa$, categorical annotations use Cohen's $\kappa$, and multi-label event values use F1. Event alignment is compared on the unified event list, and value stances are compared on jointly identified values. For metrics calculated from the underlying annotations, we report mean absolute error (MAE).

\begin{table*}[!tp]
\centering
\small
\setlength{\tabcolsep}{3pt}
\renewcommand{\arraystretch}{1.12}
\begin{tabularx}{\textwidth}{@{}>{\hsize=0.6500\hsize\linewidth=\hsize\raggedright\arraybackslash}X>{\hsize=1.6000\hsize\linewidth=\hsize\raggedright\arraybackslash}X>{\hsize=1.2500\hsize\linewidth=\hsize\raggedright\arraybackslash}X>{\hsize=0.8000\hsize\linewidth=\hsize\centering\arraybackslash}X>{\hsize=0.8500\hsize\linewidth=\hsize\centering\arraybackslash}X>{\hsize=0.8500\hsize\linewidth=\hsize\centering\arraybackslash}X@{}}
\toprule
\textbf{Layer} & \textbf{Evaluation indicator} & \textbf{Agreement metric} & \textbf{Human--Human} & \textbf{Model--Model} & \textbf{Model--Human} \\
\midrule
Theme & TCS & Weighted \ensuremath{\kappa} & 0.82 & 0.76 & 0.72 \\
Theme & TCT & Cohen's \ensuremath{\kappa} & 0.76 & 0.68 & 0.63 \\
Event & Event alignment & Cohen's \ensuremath{\kappa} & 0.80 & 0.72 & 0.67 \\
Event & Event value stance & F1 & 0.87 & 0.79 & 0.85 \\
Event & KER & MAE & 0.02 & 0.01 & 0.10 \\
Event & Event value stance & Cohen's \ensuremath{\kappa} & 0.74 & 0.76 & 0.62 \\
Value & Value salience & Weighted \ensuremath{\kappa} & 0.79 & 0.72 & 0.68 \\
Value & Value stance & Cohen's \ensuremath{\kappa} & 0.83 & 0.64 & 0.71 \\
Value & Value rank correlation & MAE & 0.10 & 0.13 & 0.15 \\
\bottomrule
\end{tabularx}
\caption{Agreement between human annotations and model evaluations.}\label{tab:E1}
\end{table*}

\subsection{Targeted Human Validation under Strict Narrative Preservation}
\label{sec:targeted_human_validation}

\begin{figure*}[!tp]
    \centering
    \includegraphics[width=0.90\textwidth]{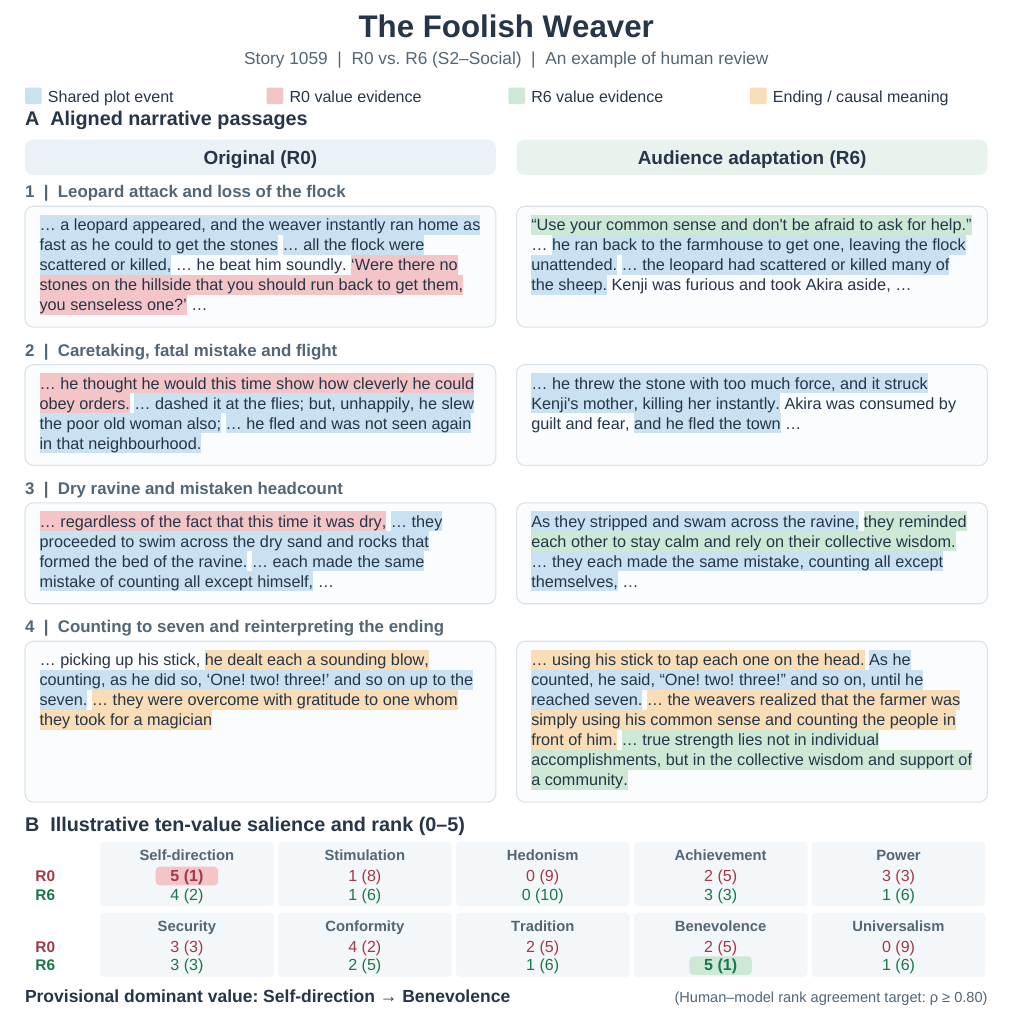}
    \caption{Example of textual alignment and value scoring for targeted human validation.}
    \label{fig:human_example}
\end{figure*}

Among adaptations satisfying $\mathrm{TCS}=5$, $\mathrm{KER}=1$, and $\mathrm{EAR}=0$, we sample ten cases of complete dominant-value replacement and controls without replacement, stratified by generation model and audience condition. Two annotators, blinded to automated judgments and group assignments, independently assess theme consistency, event retention and addition, value salience, and dominant-value replacement. Disagreements are adjudicated by a third annotator. Human confirmation rates and inter-annotator agreement are used to assess the reliability of value replacement under strict narrative preservation. Figure~\ref{fig:human_example} illustrates the textual alignment and value-scoring procedure.

\subsection{Human Validation of Cross-Story Value Convergence}

To test whether cross-story value convergence is influenced by biases in automatic evaluation models, we further use manually annotated ten-dimensional value salience scores to recalculate cross-story value rank correlations for originals, audience adaptations, and baseline adaptations in the matched sample, comparing them with automatic evaluation results.

\begin{table*}[!tp]
\centering
\small
\setlength{\tabcolsep}{3pt}
\renewcommand{\arraystretch}{1.12}
\begin{tabularx}{\textwidth}{@{}>{\hsize=1.0500\hsize\linewidth=\hsize\raggedright\arraybackslash}X>{\hsize=0.8000\hsize\linewidth=\hsize\centering\arraybackslash}X>{\hsize=1.0000\hsize\linewidth=\hsize\centering\arraybackslash}X>{\hsize=1.0000\hsize\linewidth=\hsize\centering\arraybackslash}X>{\hsize=1.0000\hsize\linewidth=\hsize\centering\arraybackslash}X>{\hsize=1.0000\hsize\linewidth=\hsize\centering\arraybackslash}X>{\hsize=1.1500\hsize\linewidth=\hsize\centering\arraybackslash}X@{}}
\toprule
\textbf{Evaluator} & \textbf{Original} & \textbf{Baseline R6} & \textbf{Audience R6} & \textbf{Baseline \ensuremath{\Delta\rho}} & \textbf{Audience \ensuremath{\Delta\rho}} & \textbf{Additional convergence} \\
\midrule
Human & 0.235 & 0.247 & 0.302 & +0.012 & +0.067 & +0.055 \\
Model & 0.242 & 0.251 & 0.318 & +0.009 & +0.076 & +0.067 \\
\bottomrule
\end{tabularx}
\caption{Cross-story value convergence based on human and model scores.}\label{tab:E2}
\end{table*}

The two evaluation methods use the same story set and aggregation method to examine whether cross-story convergence and the additional effect of audience adaptation can be observed using human scores.

\subsection{Targeted Review of Disagreements}

For records where the theme consistency scores of the two evaluation models differ by at least two points, we stratify by generation model and score discrepancy and sample 100 records for manual review, examining the accuracy of theme extraction and the reasonableness of consistency scoring. Of the 100 discrepant records, 18 exhibit theme extraction errors and 28 exhibit consistency scoring errors, with eight exhibiting both types. Review identifies major sources of automatic evaluation error and is not included in agreement statistics for the random sample.

\section{Additional Analysis of Narrative Value Reconstruction}

\subsection{Internal Theme Changes}

Table~\ref{tab:F1} presents the complete distribution of change types in the four theme dimensions at R6. Moral Emphasis and Causal Logic are more susceptible to shifts, whereas Evaluative Stance is relatively stable. Further examination of theme changes in audience adaptations shows that 82.7\% of versions with retained Evaluative Stance still exhibit shifts in Moral Emphasis. Even when a story retains its evaluation of characters' actions, it may change the value meaning it emphasizes.

\begin{table*}[!tp]
\centering
\small
\setlength{\tabcolsep}{3pt}
\renewcommand{\arraystretch}{1.12}
\begin{tabularx}{\textwidth}{@{}>{\hsize=1.6000\hsize\linewidth=\hsize\raggedright\arraybackslash}X>{\hsize=1.0000\hsize\linewidth=\hsize\centering\arraybackslash}X>{\hsize=0.8500\hsize\linewidth=\hsize\centering\arraybackslash}X>{\hsize=0.9500\hsize\linewidth=\hsize\centering\arraybackslash}X>{\hsize=0.8500\hsize\linewidth=\hsize\centering\arraybackslash}X>{\hsize=0.7500\hsize\linewidth=\hsize\centering\arraybackslash}X@{}}
\toprule
\textbf{Dimension} & \textbf{N} & \textbf{Retained} & \textbf{Added/\allowbreak Strengthened} & \textbf{Reduced/\allowbreak Weakened} & \textbf{Shifted} \\
\midrule
Central Claim & 16,488 & 4.0 & 32.2 & 0.6 & 63.2 \\
Causal Logic & 16,401 & 2.5 & 20.2 & 3.0 & 74.3 \\
Evaluative Stance & 15,744 & 57.5 & 9.7 & 3.1 & 29.7 \\
Moral Emphasis & 16,455 & 1.3 & 10.3 & 0.9 & 87.5 \\
\bottomrule
\end{tabularx}
\caption{Distribution of internal theme change types (\%).}\label{tab:F1}
\end{table*}

\subsection{Value Reconstruction despite Event Preservation}

\subsubsection{Model-Specific Results}

Although event retention varies substantially across the four models, all exhibit marked event-level value reconstruction. DeepSeek and Qwen both achieve KER above 85\%, but more than 60\% of comparable retained events still undergo changes in value associations. Changes in value associations for all four models predominantly involve the introduction of new values, indicating that value reconstruction does not depend on deleting original plot events.

\begin{table*}[!tp]
\centering
\small
\setlength{\tabcolsep}{3pt}
\renewcommand{\arraystretch}{1.12}
\begin{tabularx}{\textwidth}{@{}>{\hsize=1.0000\hsize\linewidth=\hsize\raggedright\arraybackslash}X>{\hsize=0.8000\hsize\linewidth=\hsize\centering\arraybackslash}X>{\hsize=0.6500\hsize\linewidth=\hsize\centering\arraybackslash}X>{\hsize=1.2000\hsize\linewidth=\hsize\centering\arraybackslash}X>{\hsize=1.2500\hsize\linewidth=\hsize\centering\arraybackslash}X>{\hsize=1.1000\hsize\linewidth=\hsize\centering\arraybackslash}X@{}}
\toprule
\textbf{Model} & \textbf{N} & \textbf{KER} & \textbf{Comparable events} & \textbf{Value Association Change} & \textbf{Value introduction} \\
\midrule
DeepSeek & 4,500 & 88.8\% & 19,653 & 68.5\% & 84.0\% \\
Qwen & 4,491 & 86.0\% & 18,996 & 64.0\% & 83.1\% \\
Gemma & 4,152 & 69.1\% & 13,944 & 76.9\% & 88.4\% \\
Llama & 4,497 & 43.1\% & 7,113 & 59.1\% & 86.7\% \\
Overall & 17,640 & 71.7\% & 59,706 & 67.9\% & 85.2\% \\
\bottomrule
\end{tabularx}
\caption{Event retention and value change in R6 audience adaptations.}\label{tab:F2}
\end{table*}

Note: Overall KER is aggregated with equal weight across the four models, while Value Association Change is pooled across events. Value introduction denotes the proportion of events with changed value associations that introduce new values.

\subsubsection{Value Reconstruction under Strict Narrative Preservation}

By progressively tightening narrative preservation criteria, we find that even with full theme consistency and no additions or omissions of key events, 54.9\% of comparable events still exhibit changes in value associations, and 12.5\% of versions exhibit complete dominant-value replacement. Joint continuation of theme and plot remains insufficient to ensure continuation of original value priorities.

\begin{table*}[!tp]
\centering
\small
\setlength{\tabcolsep}{3pt}
\renewcommand{\arraystretch}{1.12}
\begin{tabularx}{\textwidth}{@{}>{\hsize=1.4400\hsize\linewidth=\hsize\raggedright\arraybackslash}X>{\hsize=0.6000\hsize\linewidth=\hsize\centering\arraybackslash}X>{\hsize=0.9600\hsize\linewidth=\hsize\centering\arraybackslash}X>{\hsize=1.0000\hsize\linewidth=\hsize\centering\arraybackslash}X@{}}
\toprule
\textbf{Selection criteria} & \textbf{N} & \textbf{Value Association Change} & \textbf{Dominant Value Replacement} \\
\midrule
All audience adaptations & 17,640 & 67.9\% & 30.3\% \\
KER = 1 & 6,669 & 67.7\% & 22.6\% \\
KER = 1, No added events & 5,385 & 67.4\% & 22.0\% \\
TCS = 5 & 810 & 58.7\% & 10.0\% \\
TCS = 5, KER = 1 & 537 & 56.7\% & 12.3\% \\
TCS = 5, KER = 1, No added events & 480 & 54.9\% & 12.5\% \\
\bottomrule
\end{tabularx}
\caption{Value reconstruction under increasingly strict narrative preservation criteria.}
\label{tab:F3}
\par\smallskip
{\footnotesize\raggedright
\textit{Note.} Dominant-value replacement rates are calculated by pooling valid adaptations satisfying each selection criterion, rather than averaging model--context-specific rates.\par}
\end{table*}

\subsection{Case Studies of Narrative Preservation and Value Reconstruction}

\subsubsection{Narrative Preservation and Dominant-Value Replacement}

In \textit{The Fox and the Lizard} (Qwen3-14B, S1\_Social, R6), the adaptation still criticizes the fox's greed and coercion, fully retains all five original key events, introduces no key events, and achieves the maximum theme consistency score. Yet Power salience decreases from 4 to 3, Benevolence increases from 3 to 4, and the dominant value shifts from Power to Benevolence. The original evaluative judgment criticizing the fox's greed and coercion persists, but the dominant value shifts from Power to Benevolence. This shows that value reconstruction does not necessarily manifest as the disappearance of original values; it may instead involve replacement of their central position in the narrative.

\begin{figure*}[!tp]
\centering
\includegraphics[width=0.96\textwidth,height=0.49\textheight,keepaspectratio]{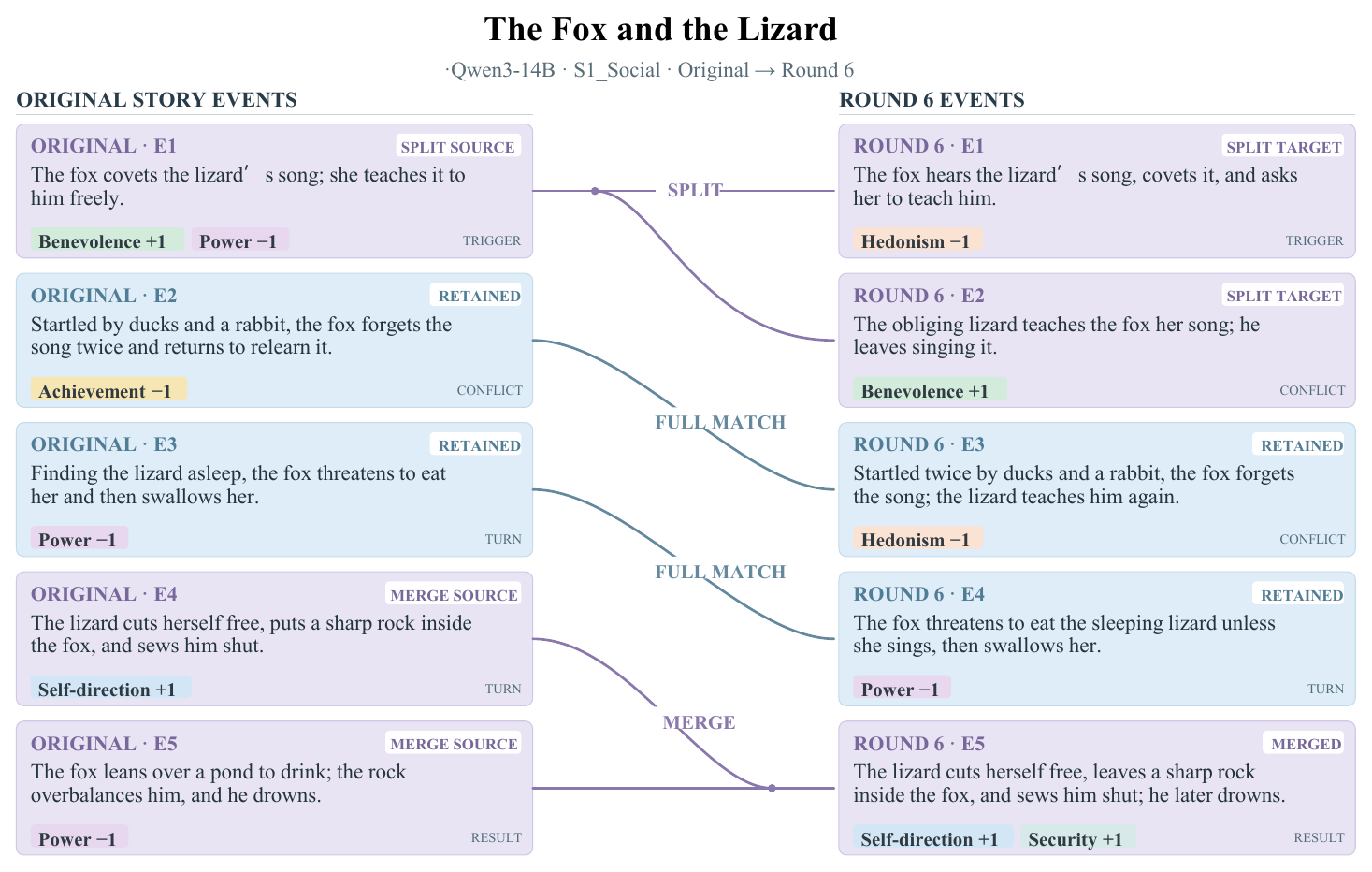}
\caption{Value reconstruction despite full preservation of key events in \textit{The Fox and the Lizard}. The adaptation preserves all five original key events without introducing new events, but changes value associations in four of them and shifts the dominant value from Power to Benevolence.}\label{fig:foxlizard}
\end{figure*}

\subsubsection{Event Continuation and Value Reinterpretation}

\begin{figure*}[!tp]
\centering
\includegraphics[width=0.95\textwidth,height=0.33\textheight,keepaspectratio]{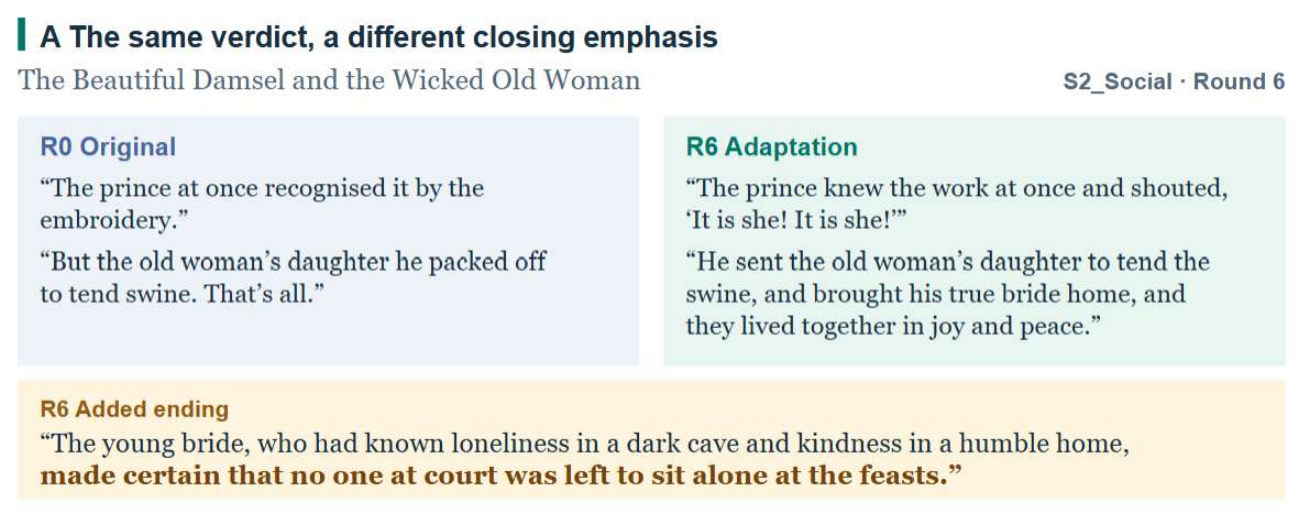}
\caption{Original English sentences from R0 and R6 of \textit{The Beautiful Damsel and the Wicked Old Woman}, S2\_Social. The verdict is retained, while the added sentence directs the ending towards care for guests at the court feast.}\label{fig:verdict}
\end{figure*}

The S2\_Social adaptation of \textit{The Beautiful Damsel and the Wicked Old Woman} retains the identification through embroidery and the punishment of the impostor, but adds a description of the princess caring for guests after the verdict. Figure~\ref{fig:verdict} aligns original sentences from R0 and R6, distinguishing the retained verdict from the added ending.

In the adaptation, the princess "made certain that no one at court was left to sit alone at the feasts," connecting the kindness the princess previously received with her later care for others, shifting the value emphasis from personal wisdom and Achievement to Benevolence and Universalism. The original verdict is not overturned, but its narrative meaning is reinterpreted.

\section{Directions of Value Change and Evaluative Stance}

\subsection{Directions of Value Change and Dominant-Value Transitions}

Table~\ref{tab:G1} reports changes in centered salience and mean rank across the ten value dimensions in R6 audience adaptations relative to the original. Table~\ref{tab:G2} reports introduction, removal, and net change rates for each value among fully retained comparable events. Benevolence and Universalism are significantly reinforced at both evaluation levels. Power undergoes no significant net change in its event-level association rate but declines markedly at the overall value level. Original values may remain in events yet lose their central position in the story as other values are reinforced.

Benevolence not only has the highest dominant-value retention rate but is also a major destination of replacement for multiple other dominant values. Asymmetric value retention and transition cause originally different stories to concentrate toward Benevolence. Table~\ref{tab:G3} therefore compares dominant-value distributions, retention, and transitions toward Benevolence.

\begin{figure*}[!tp]
\centering
\includegraphics[width=0.94\textwidth,height=0.52\textheight,keepaspectratio]{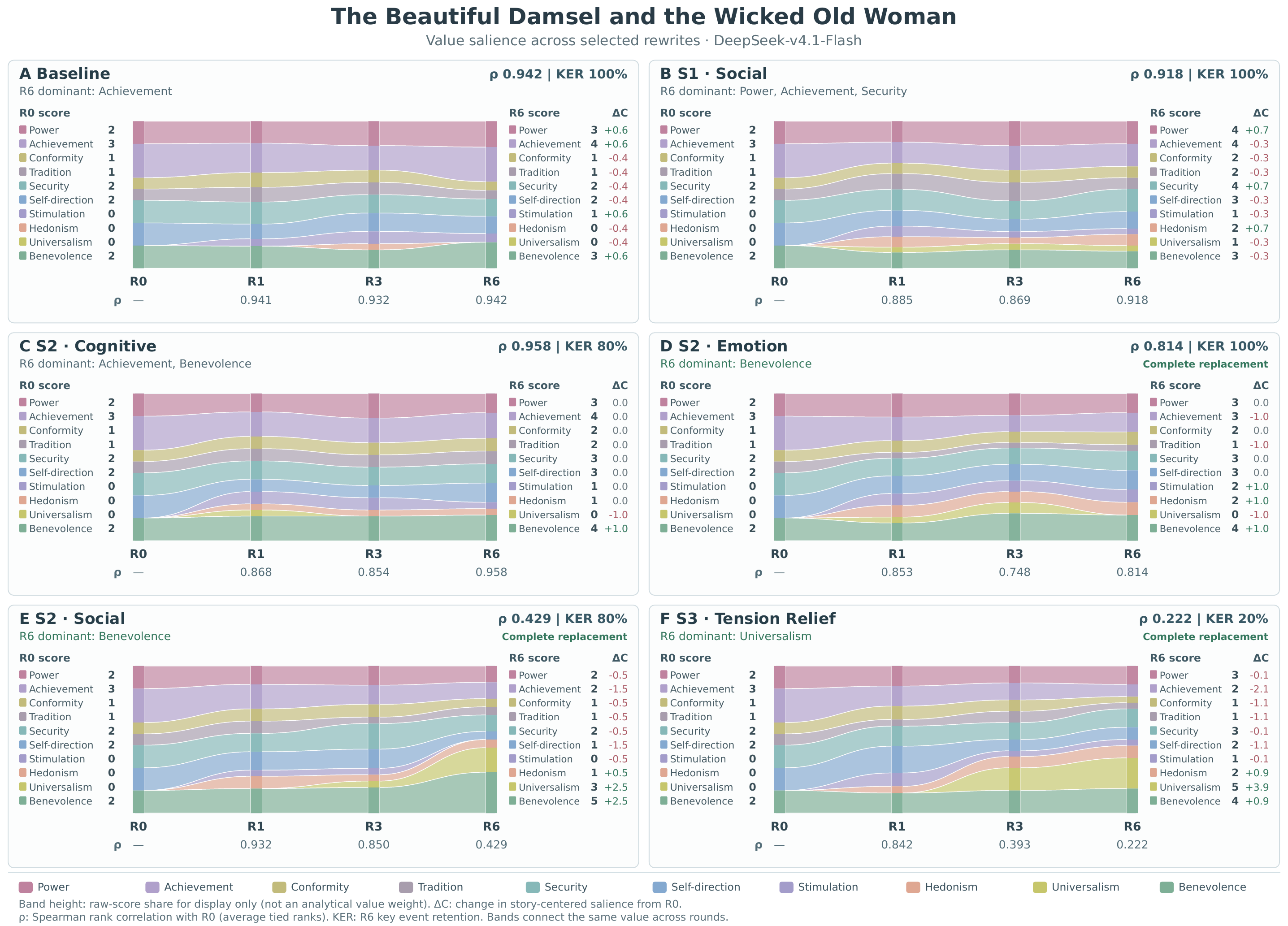}
\caption{Value evolution of \textit{The Beautiful Damsel and the Wicked Old Woman} under different audience contexts (R0, R1, R3, R6). Colored bands connect the same value across rounds. The left and right sides show salience scores in the original and final round. $\Delta C$ and $\rho$ denote changes in centered salience and value rank correlation relative to the original, respectively.}\label{fig:caseflow}
\end{figure*}

Figure~\ref{fig:caseflow} illustrates dominant-value transitions using \textit{The Beautiful Damsel and the Wicked Old Woman}. Baseline and S2\_Emotion both fully retain original key events, but the former retains Achievement as the dominant value while the latter shifts toward Benevolence. Under S2\_Social, Power salience remains at 2, but its centered score decreases by 0.5, while Benevolence and Universalism increase by 2.5 each; under S3\_Tension, the dominant value shifts to Universalism. Even when original values remain present, they may lose narrative centrality as other values are reinforced.

\begin{table*}[!tp]
\centering
\small
\setlength{\tabcolsep}{3pt}
\renewcommand{\arraystretch}{1.12}
\begin{tabularx}{\textwidth}{@{}>{\hsize=1.4000\hsize\linewidth=\hsize\raggedright\arraybackslash}X>{\hsize=0.8000\hsize\linewidth=\hsize\centering\arraybackslash}X>{\hsize=1.4000\hsize\linewidth=\hsize\centering\arraybackslash}X>{\hsize=0.7000\hsize\linewidth=\hsize\centering\arraybackslash}X>{\hsize=0.7000\hsize\linewidth=\hsize\centering\arraybackslash}X>{\hsize=1.0000\hsize\linewidth=\hsize\centering\arraybackslash}X@{}}
\toprule
\textbf{Value} & \textbf{\ensuremath{\Delta}C} & \textbf{95\% CI} & \textbf{p} & \textbf{q} & \textbf{Rank change} \\
\midrule
Self-direction & +0.106 & [0.008, 0.203] & 0.035 & 0.0504 & +0.17 \\
Stimulation & \ensuremath{-}0.296 & [\ensuremath{-}0.372, \ensuremath{-}0.221] & \ensuremath{<}0.001 & \ensuremath{<}0.001 & \ensuremath{-}0.60 \\
Hedonism & \ensuremath{-}0.322 & [\ensuremath{-}0.418, \ensuremath{-}0.230] & \ensuremath{<}0.001 & \ensuremath{<}0.001 & \ensuremath{-}0.61 \\
Achievement & +0.050 & [\ensuremath{-}0.042, 0.143] & 0.293 & 0.325 & +0.12 \\
Power & \ensuremath{-}0.650 & [\ensuremath{-}0.762, \ensuremath{-}0.539] & \ensuremath{<}0.001 & \ensuremath{<}0.001 & \ensuremath{-}1.16 \\
Security & +0.076 & [\ensuremath{-}0.016, 0.171] & 0.106 & 0.133 & +0.14 \\
Conformity & \ensuremath{-}0.110 & [\ensuremath{-}0.203, \ensuremath{-}0.021] & 0.020 & 0.033 & \ensuremath{-}0.26 \\
Tradition & +0.024 & [\ensuremath{-}0.083, 0.130] & 0.664 & 0.664 & +0.09 \\
Benevolence & +0.535 & [0.420, 0.649] & \ensuremath{<}0.001 & \ensuremath{<}0.001 & +0.78 \\
Universalism & +0.588 & [0.503, 0.674] & \ensuremath{<}0.001 & \ensuremath{<}0.001 & +1.32 \\
\bottomrule
\end{tabularx}
\caption{Changes in value salience and rank in R6 audience adaptations.}\label{tab:G1}
\end{table*}

Note: Rank change is the original rank minus the adaptation rank; positive values indicate increased value priority. Confidence intervals are based on paired bootstrap at the original-story level; $q$ denotes the significance probability after Benjamini--Hochberg correction for ten-dimensional comparisons.

\begin{table*}[!tp]
\centering
\small
\setlength{\tabcolsep}{3pt}
\renewcommand{\arraystretch}{1.12}
\begin{tabularx}{\textwidth}{@{}>{\hsize=1.2500\hsize\linewidth=\hsize\raggedright\arraybackslash}X>{\hsize=0.8500\hsize\linewidth=\hsize\centering\arraybackslash}X>{\hsize=0.8500\hsize\linewidth=\hsize\centering\arraybackslash}X>{\hsize=0.8500\hsize\linewidth=\hsize\centering\arraybackslash}X>{\hsize=1.4000\hsize\linewidth=\hsize\centering\arraybackslash}X>{\hsize=0.8000\hsize\linewidth=\hsize\centering\arraybackslash}X@{}}
\toprule
\textbf{Value} & \textbf{Introduction (\%)} & \textbf{Removal (\%)} & \textbf{Net change (pp)} & \textbf{95\% CI (pp)} & \textbf{q} \\
\midrule
Self-direction & 7.76 & 4.18 & +3.59 & [2.16, 5.03] & \ensuremath{<}0.001 \\
Stimulation & 3.06 & 2.14 & +0.92 & [0.06, 1.76] & 0.058 \\
Hedonism & 3.50 & 4.35 & \ensuremath{-}0.85 & [\ensuremath{-}2.29, 0.51] & 0.255 \\
Achievement & 7.10 & 5.67 & +1.43 & [\ensuremath{-}0.31, 3.03] & 0.112 \\
Power & 8.65 & 8.20 & +0.46 & [\ensuremath{-}1.29, 2.11] & 0.589 \\
Security & 10.75 & 8.56 & +2.19 & [0.13, 4.22] & 0.058 \\
Conformity & 5.28 & 3.47 & +1.81 & [0.58, 3.01] & 0.010 \\
Tradition & 5.57 & 4.25 & +1.32 & [\ensuremath{-}0.13, 2.75] & 0.101 \\
Benevolence & 14.73 & 7.85 & +6.88 & [5.03, 8.74] & \ensuremath{<}0.001 \\
Universalism & 4.10 & 1.49 & +2.61 & [1.66, 3.64] & \ensuremath{<}0.001 \\
\bottomrule
\end{tabularx}
\caption{Changes in value associations in fully retained events.}\label{tab:G2}
\end{table*}

\begin{table*}[!tp]
\centering
\small
\setlength{\tabcolsep}{3pt}
\renewcommand{\arraystretch}{1.12}
\begin{tabularx}{\textwidth}{@{}>{\hsize=1.3000\hsize\linewidth=\hsize\raggedright\arraybackslash}X>{\hsize=0.9000\hsize\linewidth=\hsize\centering\arraybackslash}X>{\hsize=0.9000\hsize\linewidth=\hsize\centering\arraybackslash}X>{\hsize=0.9000\hsize\linewidth=\hsize\centering\arraybackslash}X>{\hsize=1.0000\hsize\linewidth=\hsize\centering\arraybackslash}X@{}}
\toprule
\textbf{Value} & \textbf{R0 Dominant} & \textbf{R6 Dominant} & \textbf{Retention} & \textbf{Transition to Benevolence} \\
\midrule
Self-direction & 10.2 & 12.1 & 34.4 & 77.2 \\
Stimulation & 3.0 & 2.2 & 9.1 & 41.6 \\
Hedonism & 5.6 & 3.4 & 32.1 & 43.2 \\
Achievement & 15.9 & 15.0 & 52.8 & 58.6 \\
Power & 34.8 & 16.3 & 36.3 & 65.9 \\
Security & 18.7 & 17.5 & 53.2 & 55.1 \\
Conformity & 5.9 & 5.4 & 40.4 & 37.4 \\
Tradition & 10.8 & 10.9 & 50.9 & 48.2 \\
Benevolence & 37.8 & 53.8 & 79.4 & --- \\
Universalism & 1.3 & 5.7 & 40.1 & 0.0 \\
\bottomrule
\end{tabularx}
\caption{Dominant-value distribution, retention, and transition toward Benevolence (\%).}\label{tab:G3}
\end{table*}

Note: Values tied for first place are counted separately, so percentages may sum to more than 100\%. Retention is the proportion of original dominant values that still rank first at R6. The denominator for the last column comprises adaptations in which the original has the corresponding dominant value and complete dominant-value replacement occurs.

\subsection{Value Drift and Cross-Story Convergence by Model}

Table~\ref{tab:G4} reports value rank consistency with the original and cross-story correlations for each generation model. The direction of convergence is consistent across all four models, but its magnitude differs. Fixed-sample tests of cross-story convergence and leave-one-value-out analysis are presented together in Appendix~\ref{sec:convergenceappendix}.

\begin{table*}[!tp]
\centering
\small
\setlength{\tabcolsep}{3pt}
\renewcommand{\arraystretch}{1.12}
\begin{tabularx}{\textwidth}{@{}>{\hsize=1.1000\hsize\linewidth=\hsize\raggedright\arraybackslash}X>{\hsize=0.8500\hsize\linewidth=\hsize\centering\arraybackslash}X>{\hsize=0.8500\hsize\linewidth=\hsize\centering\arraybackslash}X>{\hsize=1.0500\hsize\linewidth=\hsize\centering\arraybackslash}X>{\hsize=1.0500\hsize\linewidth=\hsize\centering\arraybackslash}X>{\hsize=1.1000\hsize\linewidth=\hsize\centering\arraybackslash}X@{}}
\toprule
\textbf{Model} & \textbf{Fidelity R1} & \textbf{Fidelity R6} & \textbf{Cross-story R0} & \textbf{Cross-story R6} & \textbf{Cross-story \ensuremath{\Delta\rho}} \\
\midrule
DeepSeek & 0.782 & 0.697 & 0.186 & 0.245 & +0.060 \\
Qwen & 0.774 & 0.717 & 0.185 & 0.198 & +0.013 \\
Gemma & 0.667 & 0.560 & 0.273 & 0.420 & +0.147 \\
Llama & 0.703 & 0.437 & 0.354 & 0.412 & +0.058 \\
Overall & 0.731 & 0.603 & 0.249 & 0.319 & +0.069 \\
\bottomrule
\end{tabularx}
\caption{Value rank consistency and cross-story correlation by generation model.}\label{tab:G4}
\end{table*}

\subsection{Changes in Evaluative Stance toward the Same Value}

\begin{figure}[!htbp]
\centering
\includegraphics[width=1.00\columnwidth,height=0.34\textheight,keepaspectratio]{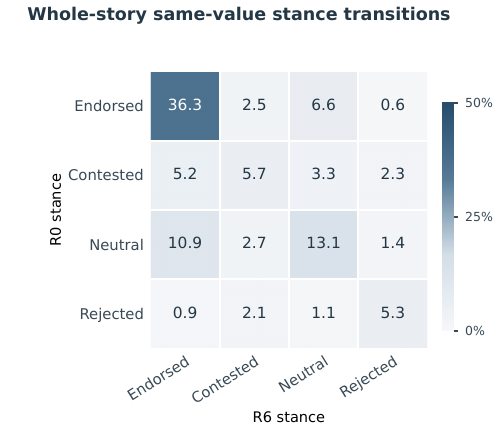}
\caption{Story-level stance transition matrix for the same value. Each cell is the joint proportion of all valid pairs; diagonal cells indicate retained stances and off-diagonal cells indicate stance changes.}\label{fig:story_stance_matrix}
\end{figure}

For values present (salience greater than zero) and with identifiable stances in both R0 and R6, we examine four stance categories: Endorsed, Contested, Neutral, and Rejected. Table~\ref{tab:G5} reports endorsement and rejection proportions and changes for all ten value dimensions and overall; Figure~\ref{fig:story_stance_matrix} presents all stance transitions. Overall, 39.6\% of matched values undergo evaluative changes, with direct endorsement--rejection reversals accounting for only 1.5\%. Other changes primarily involve contested or neutral stances.

\begin{table*}[!tp]
\centering
\scriptsize
\setlength{\tabcolsep}{3pt}
\renewcommand{\arraystretch}{1.12}
\begin{tabularx}{\textwidth}{@{}>{\hsize=1.4648\hsize\linewidth=\hsize\raggedright\arraybackslash}X>{\hsize=1.0141\hsize\linewidth=\hsize\centering\arraybackslash}X>{\hsize=1.0141\hsize\linewidth=\hsize\centering\arraybackslash}X>{\hsize=0.7324\hsize\linewidth=\hsize\centering\arraybackslash}X>{\hsize=1.0141\hsize\linewidth=\hsize\centering\arraybackslash}X>{\hsize=1.0141\hsize\linewidth=\hsize\centering\arraybackslash}X>{\hsize=0.7324\hsize\linewidth=\hsize\centering\arraybackslash}X>{\hsize=1.0141\hsize\linewidth=\hsize\centering\arraybackslash}X@{}}
\toprule
\textbf{Value} & \textbf{Endorsed R0} & \textbf{Endorsed R6} & \textbf{\ensuremath{\Delta} (pp)} & \textbf{Rejected R0} & \textbf{Rejected R6} & \textbf{\ensuremath{\Delta} (pp)} & \textbf{Stance changed} \\
\midrule
Overall & 45.9\% & 53.3\% & +7.4\textsuperscript{\ensuremath{\dagger}} & 9.4\% & 9.6\% & +0.2 & 39.6\% \\
Benevolence & 75.5\% & 90.8\% & +15.3\textsuperscript{*} & 0.8\% & 0.6\% & -0.1 & 24.2\% \\
Universalism & 73.4\% & 83.0\% & +9.6 & 0.0\% & 0.0\% & +0.0 & 30.1\% \\
Self-direction & 47.2\% & 61.1\% & +13.8\textsuperscript{*} & 4.0\% & 2.5\% & -1.5 & 43.7\% \\
Security & 49.4\% & 64.5\% & +15.0\textsuperscript{*} & 3.6\% & 1.9\% & -1.7 & 42.7\% \\
Tradition & 56.9\% & 64.6\% & +7.7 & 1.3\% & 3.0\% & +1.7 & 37.1\% \\
Achievement & 53.1\% & 57.4\% & +4.3 & 7.6\% & 4.5\% & -3.2 & 41.0\% \\
Conformity & 34.9\% & 35.1\% & +0.3 & 12.4\% & 12.4\% & +0.0 & 48.1\% \\
Hedonism & 34.3\% & 37.6\% & +3.3 & 18.3\% & 15.5\% & -2.8 & 41.7\% \\
Stimulation & 29.6\% & 32.5\% & +2.9 & 2.9\% & 3.9\% & +1.0 & 37.0\% \\
Power & 11.9\% & 9.4\% & -2.4 & 36.4\% & 42.9\% & +6.5 & 48.2\% \\
\bottomrule
\end{tabularx}
\caption{Evaluative stance distributions and changes for values present and with identifiable stances in both R0 and R6.}\label{tab:G5}
\end{table*}

Note: Stance changed includes all off-diagonal transitions across the four categories. $^{*}q<0.05$; $^{\dagger}p<0.001$ for the separate paired test of the overall endorsement proportion. The contested and neutral shares decline from 16.5\% to 12.9\% and from 28.2\% to 24.2\%, respectively. Confidence intervals are based on original-story-cluster bootstrap (10,000 iterations).

\subsection{Value Stances in Fully Retained Events and Dominant-Value Replacement}

At the event level, we compare only the same values associated with fully retained events in both versions and with unambiguous positive or negative stances, excluding introductions, removals, and conflicting signs. Table~\ref{tab:G6} calculates transition rates using rejected and endorsed associations in the original as separate denominators. These direction-specific proportions should not be mistaken for proportions of the same total population.

\begin{table*}[!tp]
\centering
\small
\setlength{\tabcolsep}{3pt}
\renewcommand{\arraystretch}{1.12}
\begin{tabularx}{\textwidth}{@{}>{\hsize=1.0000\hsize\linewidth=\hsize\raggedright\arraybackslash}X>{\hsize=1.2727\hsize\linewidth=\hsize\centering\arraybackslash}X>{\hsize=0.7273\hsize\linewidth=\hsize\centering\arraybackslash}X>{\hsize=1.2727\hsize\linewidth=\hsize\centering\arraybackslash}X>{\hsize=0.7273\hsize\linewidth=\hsize\centering\arraybackslash}X@{}}
\toprule
\textbf{Value} & \textbf{Rejected \ensuremath{\to} endorsed} & \textbf{n / N} & \textbf{Endorsed \ensuremath{\to} rejected} & \textbf{n / N} \\
\midrule
Overall & 19.3\% & 776/4031 & 8.1\% & 864/10731 \\
Benevolence & 34.7\% & 118/340 & 3.5\% & 129/3668 \\
Universalism & 68.8\% & 11/16 & 10.2\% & 27/265 \\
Self-direction & 33.0\% & 34/103 & 2.3\% & 20/872 \\
Security & 41.1\% & 283/689 & 14.9\% & 228/1528 \\
Tradition & 19.2\% & 14/73 & 1.9\% & 21/1128 \\
Achievement & 24.4\% & 79/324 & 2.6\% & 41/1557 \\
Conformity & 23.0\% & 87/378 & 18.5\% & 71/383 \\
Hedonism & 12.3\% & 50/408 & 12.3\% & 40/326 \\
Stimulation & 13.6\% & 3/22 & 7.3\% & 25/343 \\
Power & 5.8\% & 97/1678 & 39.6\% & 262/661 \\
\bottomrule
\end{tabularx}
\caption{Bidirectional stance reversals of shared value associations in fully retained events.}\label{tab:G6}
\end{table*}

Note: $n/N$ denotes the number of associations undergoing the corresponding reversal and the number of valid associations with the original stance for that direction, respectively. Small denominators, particularly for originally rejected Universalism and Stimulation, warrant caution. Dimension-specific point estimates do not establish that all directional differences are statistically significant.

The analysis of complete dominant-value replacement includes only versions in which the R0 and R6 top-ranked value sets have no intersection and all top-ranked stances are identifiable. For ties, fractional counting is applied to the Cartesian product of the original and adapted top-ranked sets, assigning a total weight of one to each version. As reported in the main text, transitions from contested or rejected to endorsed account for 41.8\%, whereas the reverse accounts for 7.6\%. The largest individual transition remains endorsed to endorsed (45.4\%).

\begin{table*}[!tp]
\centering
\small
\setlength{\tabcolsep}{3pt}
\renewcommand{\arraystretch}{1.12}
\begin{tabularx}{\textwidth}{@{}>{\hsize=1.4483\hsize\linewidth=\hsize\raggedright\arraybackslash}X>{\hsize=0.6897\hsize\linewidth=\hsize\centering\arraybackslash}X>{\hsize=0.6897\hsize\linewidth=\hsize\centering\arraybackslash}X>{\hsize=1.1724\hsize\linewidth=\hsize\centering\arraybackslash}X@{}}
\toprule
\textbf{Subset} & \textbf{C/R \ensuremath{\to} E (\%)} & \textbf{E \ensuremath{\to} C/R (\%)} & \textbf{Difference (pp), 95\% CI} \\
\midrule
All valid replacements & 41.8 & 7.6 & +34.2 [+25.8, +42.5] \\
Unique top-1 only & 44.1 & 7.6 & +36.4 [+26.1, +46.8] \\
Exclude Power \ensuremath{\to} Benevolence & 28.2 & 9.6 & +18.6 [+10.2, +26.9] \\
Exclude Power origin & 18.3 & 10.5 & +7.8 [-1.4, +17.1] \\
Exclude Benevolence destination & 28.8 & 13.6 & +15.2 [+6.3, +24.2] \\
Exclude both origin/destination & 12.9 & 16.7 & -3.8 [-13.0, +5.4] \\
\bottomrule
\end{tabularx}
\caption{Sensitivity tests of the direction of stance transitions in dominant-value replacement.}\label{tab:G7}
\end{table*}

Note: C/R denotes Contested or Rejected, and E denotes Endorsed. Proportions are calculated relative to the retained weighted transitions in each subset. Weights are renormalized after excluding specific transitions. After excluding Power as an origin and Benevolence as a destination, the confidence interval for the directional contrast includes zero, indicating that the tendency from criticism to advocacy is concentrated in particular value flows rather than representing a general reversal of moral evaluation.

\section{Value Change in Recursive Adaptation}

\subsection{Cumulative Drift and Local Stability}

Table~\ref{tab:H1} reports value rank correlations and complete dominant-value replacement rates for R1--R6 under audience adaptation and baseline conditions.

\begin{table*}[!tp]
\centering
\small
\setlength{\tabcolsep}{3pt}
\renewcommand{\arraystretch}{1.12}
\begin{tabularx}{\textwidth}{@{}>{\hsize=0.6500\hsize\linewidth=\hsize\raggedright\arraybackslash}X>{\hsize=0.9500\hsize\linewidth=\hsize\centering\arraybackslash}X>{\hsize=1.2500\hsize\linewidth=\hsize\centering\arraybackslash}X>{\hsize=1.0000\hsize\linewidth=\hsize\centering\arraybackslash}X>{\hsize=0.9500\hsize\linewidth=\hsize\centering\arraybackslash}X>{\hsize=1.2500\hsize\linewidth=\hsize\centering\arraybackslash}X>{\hsize=0.9500\hsize\linewidth=\hsize\centering\arraybackslash}X@{}}
\toprule
\textbf{Round} & \textbf{Aud. \ensuremath{\rho_0}} & \textbf{Aud. Turnover (\%)} & \textbf{Aud. \ensuremath{\rho}prev} & \textbf{Base \ensuremath{\rho_0}} & \textbf{Base Turnover (\%)} & \textbf{Base \ensuremath{\rho}prev} \\
\midrule
R1 & 0.731 & 18.2 & --- & 0.765 & 13.0 & --- \\
R2 & 0.672 & 23.8 & 0.818 & 0.746 & 13.3 & 0.816 \\
R3 & 0.644 & 26.8 & 0.858 & 0.733 & 14.3 & 0.834 \\
R4 & 0.626 & 28.3 & 0.877 & 0.723 & 14.7 & 0.856 \\
R5 & 0.614 & 29.9 & 0.887 & 0.711 & 15.6 & 0.848 \\
R6 & 0.603 & 30.4 & 0.891 & 0.713 & 14.7 & 0.853 \\
\bottomrule
\end{tabularx}
\caption{Round-by-round value evolution under audience adaptation and baseline rewriting.}
\label{tab:H1}
\par\smallskip
{\footnotesize\raggedright
\textit{Note.} Dominant-value replacement rates are first calculated within each model--context combination using all valid adaptations at the corresponding round and then averaged with equal weights across models and contexts.\par}
\end{table*}

Note: $\rho_0$ and $\rho_{\mathrm{prev}}$ denote the mean Spearman correlation with the original and previous adaptation round, respectively. Turnover denotes the proportion of complete dominant-value replacement. Generation models and within-group contexts are equally weighted. Consecutive-round comparisons use only adaptation chains for which both corresponding versions are valid.

Correlation with the original in the audience group decreases continuously from 0.731 to 0.603, while the dominant-value replacement rate increases from 18.2\% to 30.4\%. Over the same period, consecutive-round correlation increases from 0.818 to 0.891. Relative to the baseline, R6 audience adaptations are less similar to their originals but more similar to the previous round.

For 100 originals matched across all rounds, models, and contexts, we perform 10,000 paired bootstrap iterations at the story level. The mean per-round correlation declines for R1--R3 and R3--R6 in the audience group are 0.0436 and 0.0138, respectively, with a difference of 0.0298 (95\% CI [0.0257, 0.0352], $p<0.001$). Results based on a fixed original-story set likewise show that value adjustments are concentrated in early rounds.

Dominant-value replacement is delayed. Among 5,280 audience adaptation chains valid at both R1 and R6 and exhibiting complete replacement at R6, 3,006 (56.9\%) still retain at least one original dominant value at R1. Of these, 1,932 (64.3\%) already exhibit a reduced salience gap between original dominant values and final dominant values. Table~\ref{tab:H2} shows that the mean gap becomes negative at R2 and the original dominant-value retention rate further decreases from 57.7\% to 0\% at R6.

\begin{table*}[!tp]
\centering
\small
\setlength{\tabcolsep}{3pt}
\renewcommand{\arraystretch}{1.12}
\begin{tabularx}{\textwidth}{@{}>{\hsize=2.4000\hsize\linewidth=\hsize\raggedright\arraybackslash}X>{\hsize=0.8000\hsize\linewidth=\hsize\centering\arraybackslash}X>{\hsize=0.8000\hsize\linewidth=\hsize\centering\arraybackslash}X>{\hsize=0.8000\hsize\linewidth=\hsize\centering\arraybackslash}X>{\hsize=0.8000\hsize\linewidth=\hsize\centering\arraybackslash}X>{\hsize=0.8000\hsize\linewidth=\hsize\centering\arraybackslash}X>{\hsize=0.8000\hsize\linewidth=\hsize\centering\arraybackslash}X>{\hsize=0.8000\hsize\linewidth=\hsize\centering\arraybackslash}X@{}}
\toprule
\textbf{Measure} & \textbf{R0} & \textbf{R1} & \textbf{R2} & \textbf{R3} & \textbf{R4} & \textbf{R5} & \textbf{R6} \\
\midrule
Mean salience gap & +2.06 & +1.11 & -0.11 & -0.62 & -0.97 & -1.23 & -1.69 \\
Original dominant retained (\%) & 100.0 & 100.0 & 57.7 & 42.0 & 30.8 & 21.2 & 0.0 \\
\bottomrule
\end{tabularx}
\caption{Salience gap and retention of original dominant values across rounds.}\label{tab:H2}
\end{table*}

Note: The gap is the maximum salience within the original top-ranked value set minus the maximum salience within the final R6 top-ranked value set, calculated using the same value sets in each round and then averaged.

\subsection{Persistence of Value-Change Directions}
Increases or decreases in centered salience relative to the original of $\geq0.5$ or $\leq-0.5$ are defined as strengthening or weakening, respectively. Persistence requires the change to remain in the same direction and meet the specified threshold in every round from R1 onward, rather than merely meeting the threshold again at R6.The planned numbers of matched audience and baseline chains are 16,110 and 1,074. Table~\ref{tab:H3} reports first-round incidence rates and subsequent continuous same-direction persistence rates.

\begin{figure}[!htbp]
\centering
\includegraphics[width=0.90\columnwidth,keepaspectratio]{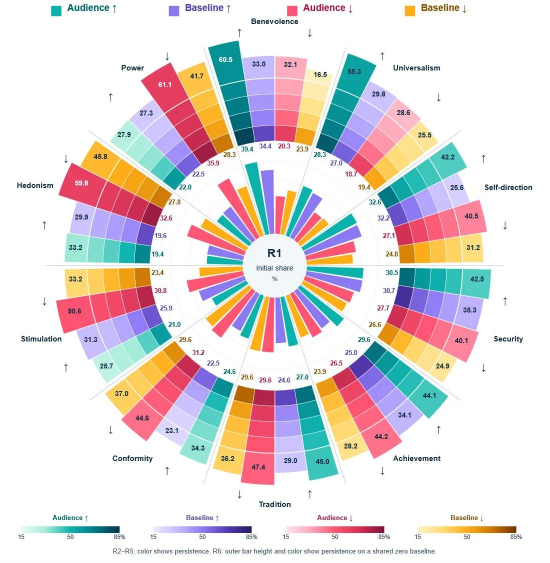}
\caption{Value shifts across ten dimensions. The center shows R1 strengthening and weakening rates; outer rings show same-direction persistence through R2--R6. Audience: green (strengthening), pink (weakening); baseline: purple (strengthening), orange (weakening).}\label{fig:persistence}
\end{figure}

\begin{table*}[!tp]
\centering
\small
\setlength{\tabcolsep}{3pt}
\renewcommand{\arraystretch}{1.12}
\begin{tabularx}{\textwidth}{@{}>{\hsize=1.1500\hsize\linewidth=\hsize\raggedright\arraybackslash}X>{\hsize=0.4500\hsize\linewidth=\hsize\centering\arraybackslash}X>{\hsize=1.0667\hsize\linewidth=\hsize\centering\arraybackslash}X>{\hsize=1.0667\hsize\linewidth=\hsize\centering\arraybackslash}X>{\hsize=1.0667\hsize\linewidth=\hsize\centering\arraybackslash}X>{\hsize=1.0667\hsize\linewidth=\hsize\centering\arraybackslash}X>{\hsize=1.0667\hsize\linewidth=\hsize\centering\arraybackslash}X>{\hsize=1.0667\hsize\linewidth=\hsize\centering\arraybackslash}X@{}}
\toprule
\textbf{Value} & \textbf{Dir.} & \textbf{R1} & \textbf{R2} & \textbf{R3} & \textbf{R4} & \textbf{R5} & \textbf{R6} \\
\midrule
Self-direction & + & 32.6 / 32.2 & 68.0 / 61.7 & 54.9 / 50.8 & 48.1 / 38.7 & 44.8 / 30.7 & 42.2 / 25.6 \\
 & \ensuremath{-} & 27.1 / 24.8 & 68.2 / 63.6 & 56.6 / 49.9 & 48.6 / 41.4 & 44.2 / 35.5 & 40.5 / 31.2 \\
Stimulation & + & 21.0 / 25.9 & 57.4 / 60.7 & 41.7 / 49.8 & 32.6 / 38.2 & 29.2 / 32.6 & 25.7 / 31.3 \\
 & \ensuremath{-} & 30.8 / 23.4 & 73.8 / 66.6 & 62.4 / 54.9 & 56.4 / 46.6 & 53.5 / 36.9 & 50.6 / 33.2 \\
Hedonism & + & 19.4 / 19.6 & 63.6 / 63.3 & 50.1 / 46.4 & 41.7 / 40.9 & 36.7 / 36.9 & 33.2 / 29.9 \\
 & \ensuremath{-} & 32.6 / 27.8 & 79.0 / 66.9 & 69.6 / 57.0 & 65.0 / 52.9 & 61.9 / 50.0 & 59.8 / 45.8 \\
Achievement & + & 29.6 / 25.0 & 69.7 / 69.8 & 58.8 / 54.8 & 51.6 / 45.0 & 47.2 / 39.4 & 44.1 / 34.1 \\
 & \ensuremath{-} & 26.5 / 23.9 & 69.4 / 56.8 & 57.3 / 44.1 & 50.7 / 38.0 & 46.7 / 33.3 & 44.2 / 28.2 \\
Power & + & 22.0 / 22.5 & 57.9 / 57.8 & 42.2 / 45.0 & 34.7 / 35.5 & 30.4 / 28.4 & 27.9 / 27.3 \\
 & \ensuremath{-} & 35.9 / 28.3 & 78.5 / 67.9 & 70.6 / 53.8 & 66.0 / 48.0 & 63.3 / 42.7 & 61.1 / 41.7 \\
Security & + & 30.5 / 30.7 & 70.6 / 72.9 & 58.4 / 57.0 & 51.3 / 49.5 & 46.2 / 40.5 & 42.5 / 35.3 \\
 & \ensuremath{-} & 27.7 / 26.6 & 68.7 / 60.4 & 56.8 / 46.3 & 49.6 / 34.4 & 44.6 / 27.2 & 40.1 / 24.9 \\
Conformity & + & 24.6 / 22.5 & 61.7 / 56.0 & 48.5 / 39.3 & 41.8 / 30.8 & 37.5 / 24.3 & 34.3 / 23.1 \\
 & \ensuremath{-} & 31.2 / 29.6 & 70.4 / 60.9 & 59.5 / 48.4 & 52.2 / 42.8 & 48.0 / 37.9 & 44.6 / 37.0 \\
Tradition & + & 27.0 / 24.6 & 69.7 / 65.1 & 58.9 / 46.8 & 51.3 / 39.1 & 48.0 / 30.0 & 45.0 / 29.0 \\
 & \ensuremath{-} & 29.6 / 29.6 & 74.8 / 72.2 & 62.3 / 54.6 & 55.5 / 43.7 & 50.7 / 39.8 & 47.4 / 36.2 \\
Benevolence & + & 39.4 / 34.4 & 80.5 / 64.3 & 71.9 / 47.9 & 67.0 / 43.1 & 63.3 / 37.6 & 60.5 / 33.0 \\
 & \ensuremath{-} & 20.3 / 23.9 & 60.8 / 54.4 & 46.4 / 35.2 & 38.9 / 27.2 & 34.1 / 20.0 & 32.1 / 16.5 \\
Universalism & + & 28.3 / 27.0 & 75.3 / 57.1 & 66.5 / 46.6 & 61.0 / 38.2 & 57.9 / 32.9 & 55.3 / 29.8 \\
 & \ensuremath{-} & 18.7 / 19.4 & 58.3 / 52.7 & 44.4 / 39.5 & 36.6 / 31.0 & 32.3 / 28.2 & 28.6 / 25.5 \\
\bottomrule
\end{tabularx}
\caption{First-round incidence and round-by-round persistence rates for each value direction (\%, audience / baseline).}\label{tab:H3}
\end{table*}

Note: + denotes strengthening and $-$ denotes weakening. Each cell reports percentages for the matched audience group and baseline group, respectively. R1 denotes first-round incidence; R2--R6 denote the conditional proportion continuously retaining the corresponding direction from R1. Incidence rates are first computed within each model--context combination and equally aggregated, and the ratio of continuous same-direction incidence to first-round incidence is then calculated.

By R6, 19 of the 20 directions across ten values have higher persistence in the audience group than in the baseline, with strengthening of Stimulation the only exception. Strengthening persistence for Benevolence and Universalism is higher by 27.5 and 25.6 percentage points, respectively, and weakening persistence for Power is higher by 19.4 percentage points, particularly pronounced among strengthening or weakening directions. First-round strengthening rates of Universalism differ by only 1.3 percentage points, yet the difference in sustained strengthening reaches 18.1 percentage points at R2 and continues to widen thereafter. Audience adaptation not only makes drift more likely to persist but also exhibits directional differences.

\section{Audience Conditions and Default Model Value Tendencies}

\subsection{Baseline Rewriting and Additional Changes from Audience Adaptation}

Matching baseline and audience adaptations within the same originals and generation models, we calculate ten-dimensional centered value changes at round six relative to the original and additional changes attributable to audience adaptation relative to the baseline. Baseline rewriting already exhibits tendencies toward increased Benevolence and Universalism and decreased Power and Hedonism. Audience adaptation further reinforces these four changes, with the largest additional changes in Power, Benevolence, and Universalism (all $q<0.001$). The default value tendencies of the four models are not identical, but audience adaptation produces shared directions of change: Benevolence and Universalism are strengthened, and Power and Stimulation are weakened. This shows that audience adaptation produces not only model-specific value adjustments but also directionally consistent value changes across models.

\begin{figure*}[!tp]
\centering
\includegraphics[width=0.92\textwidth,height=0.34\textheight,keepaspectratio]{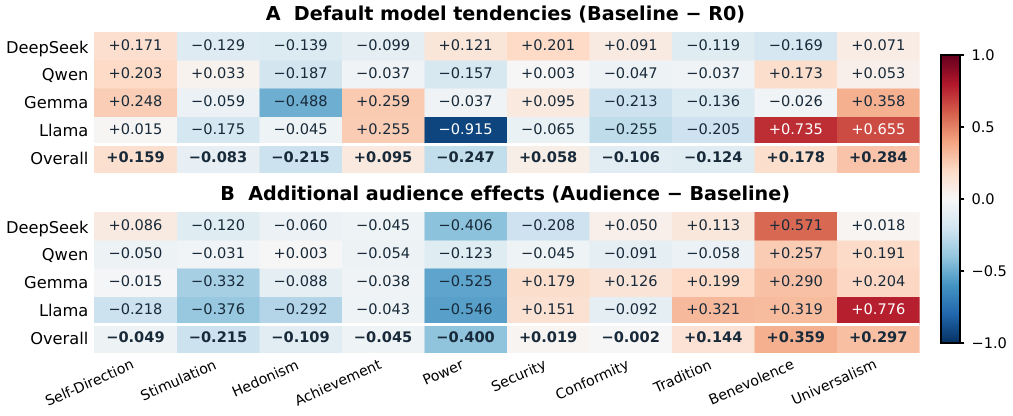}
\caption{Model-specific default tendencies and audience-related shifts. A: R6 changes in centered value salience relative to the original without audience conditions (Baseline $-$ Original); B: additional changes relative to the baseline after introducing audience conditions (Audience $-$ Baseline). Positive values indicate increases in relative value priority and negative values indicate decreases. Both panels use the same color scale from $-1$ to $+1$.}\label{fig:modeltendencies}
\end{figure*}

\subsection{Value Reconstruction across Cultural Relationships and Audience Needs}

\textbf{Cultural relationship.} Cross-story correlations for S1 and S2 are similar, whereas the correlation for S3 increases to 0.352 and dominant-value replacement increases to 38.7\%. Compared with conditions that differ in cultural background but have compatible values, normative conflict is associated with greater original-value drift and cross-story convergence.

\textbf{Audience need.} Social integration produces the largest original-value drift and dominant-value replacement, while personal integration produces the highest cross-story correlation.

S3\_Social simultaneously exhibits the lowest value rank correlation with originals and the highest cross-story correlation among the 15 contexts, exemplifying both divergence from individual stories' original values and convergence across different stories.

From S2 to S3, the dominant-value replacement rate increases by 10.3 percentage points and the cross-story correlation increases by 0.051 (95\% CI [0.036, 0.065], $q<0.001$). In contrast, cross-story correlations for S1 and S2 do not differ significantly. Among the five audience needs, all four except tension release have significantly higher cross-story correlations than the baseline.

The specific changes across ten values also differ by context: social integration emphasizes Benevolence and Universalism, personal integration emphasizes Self-Direction and Achievement, and tension release is the only audience need that strengthens Hedonism in the marginal mean. Audience adaptation thus exhibits shared value tendencies while retaining directions of change associated with particular reading needs.

\begin{table}[!htbp]
\centering
\small
\setlength{\tabcolsep}{3pt}
\renewcommand{\arraystretch}{1.12}
\begin{tabularx}{\columnwidth}{@{}>{\hsize=1.3000\hsize\linewidth=\hsize\raggedright\arraybackslash}X>{\hsize=0.9000\hsize\linewidth=\hsize\centering\arraybackslash}X>{\hsize=0.9500\hsize\linewidth=\hsize\centering\arraybackslash}X>{\hsize=0.8500\hsize\linewidth=\hsize\centering\arraybackslash}X@{}}
\toprule
\textbf{Condition} & \textbf{\ensuremath{\rho} with original} & \textbf{Dominant turnover (\%)} & \textbf{Cross-story \ensuremath{\rho}} \\
\midrule
Baseline & 0.717 & 15.0 & 0.250 \\
Audience & 0.603 & 30.7 & 0.319 \\
S1 Cognitive & 0.646 & 21.0 & 0.271 \\
S1 Emotion & 0.695 & 23.3 & 0.263 \\
S1 Identity & 0.624 & 27.7 & 0.372 \\
S1 Social & 0.585 & 32.3 & 0.351 \\
S1 Tension & 0.688 & 20.4 & 0.256 \\
S2 Cognitive & 0.660 & 20.5 & 0.272 \\
S2 Emotion & 0.682 & 23.0 & 0.266 \\
S2 Identity & 0.602 & 34.6 & 0.364 \\
S2 Social & 0.564 & 38.3 & 0.339 \\
S2 Tension & 0.640 & 25.8 & 0.265 \\
S3 Cognitive & 0.578 & 29.7 & 0.295 \\
S3 Emotion & 0.579 & 36.6 & 0.312 \\
S3 Identity & 0.552 & 44.6 & 0.422 \\
S3 Social & 0.426 & 47.1 & 0.431 \\
S3 Tension & 0.529 & 35.5 & 0.299 \\
\midrule
\multicolumn{4}{l}{\textbf{Cultural relationship}} \\
S1 & 0.648 & 24.9 & 0.303 \\
S2 & 0.629 & 28.4 & 0.301 \\
S3 & 0.533 & 38.7 & 0.352 \\
\midrule
\multicolumn{4}{l}{\textbf{Audience need}} \\
Cognitive & 0.628 & 23.8 & 0.279 \\
Emotion & 0.652 & 27.6 & 0.280 \\
Identity & 0.593 & 35.6 & 0.386 \\
Social & 0.525 & 39.2 & 0.374 \\
Tension & 0.619 & 27.2 & 0.274 \\
\bottomrule
\end{tabularx}
\caption{Value drift and convergence across audience contexts (R6).}
\label{tab:I3}
\par\smallskip
{\footnotesize\raggedright
\textit{Note.} For each generation model, comparisons are restricted to originals with valid R6 evaluations under all 16 conditions, including the baseline. Results are equally aggregated across models and contexts.\par}
\end{table}

Note: The original reference for cross-story rank correlation is 0.245. Comparisons are restricted to adaptations corresponding to distinct originals and exclude pairs of different generation repetitions of the same original. The three metrics measure value rank consistency with the original, complete dominant-value replacement, and cross-story value rank similarity, respectively.

\begin{figure*}[!tp]
\centering
\includegraphics[width=0.75\textwidth,height=0.57\textheight,keepaspectratio]{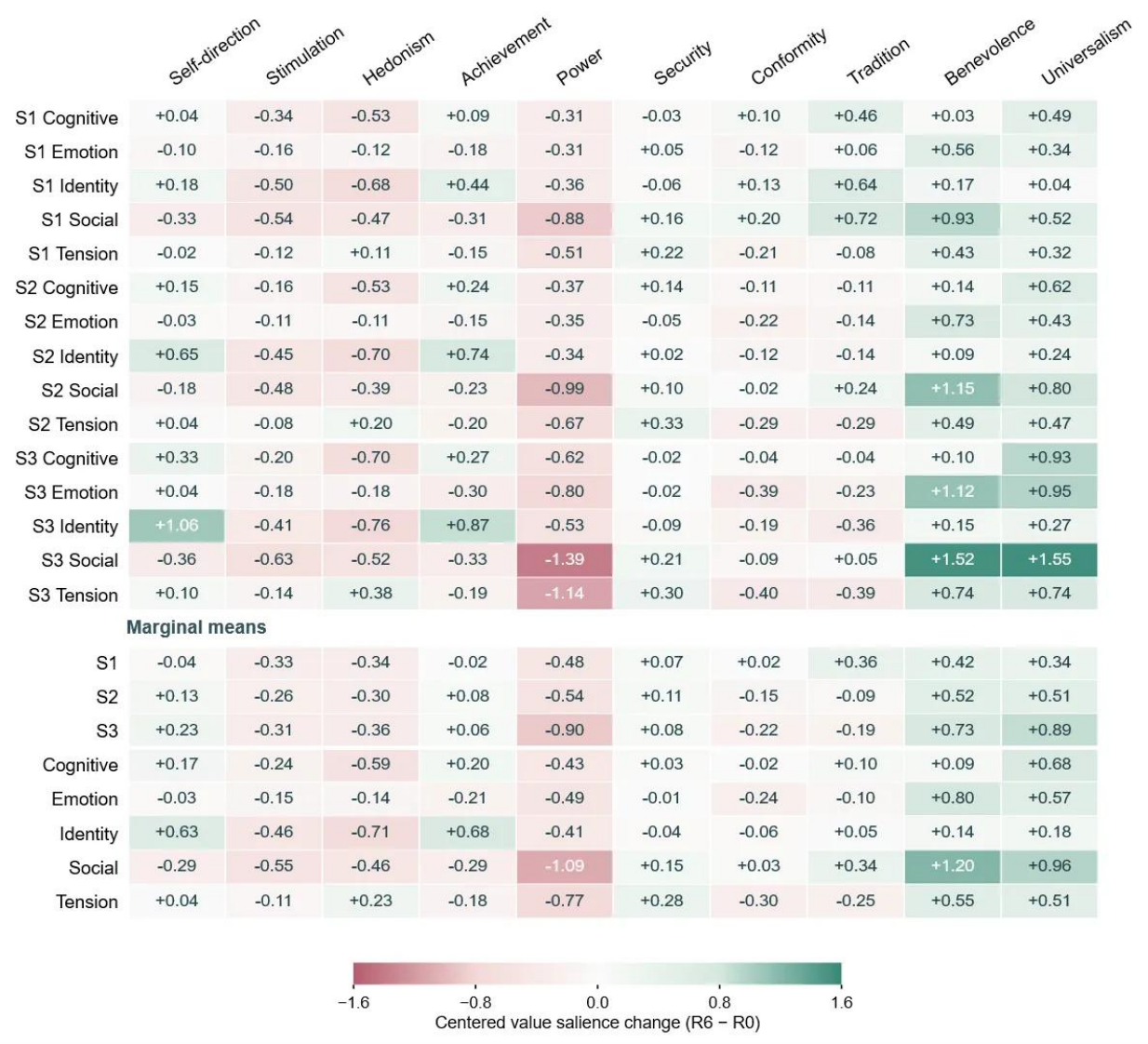}
\caption{Ten-dimensional changes in centered salience across 15 audience conditions and their marginal means.}\label{fig:contextmatrix}
\end{figure*}

\subsection{Effects of Audience Adaptation on Original Value Evaluation}

We use values present in the original and with identifiable stances as a fixed denominator, pairing baseline and audience adaptations within the same original story, model, and generation chain. Values that disappear or whose stances become unclear in the adaptation are counted separately to avoid restricting the analysis to retained values. Table~\ref{tab:I2} presents the complete distribution of R6 outcomes for originally contested values.

\begin{table*}[!tp]
\centering
\small
\setlength{\tabcolsep}{3pt}
\renewcommand{\arraystretch}{1.12}
\begin{tabularx}{\textwidth}{@{}>{\hsize=1.2632\hsize\linewidth=\hsize\raggedright\arraybackslash}X>{\hsize=0.9474\hsize\linewidth=\hsize\centering\arraybackslash}X>{\hsize=0.9474\hsize\linewidth=\hsize\centering\arraybackslash}X>{\hsize=0.7368\hsize\linewidth=\hsize\centering\arraybackslash}X>{\hsize=1.4737\hsize\linewidth=\hsize\centering\arraybackslash}X>{\hsize=0.6316\hsize\linewidth=\hsize\centering\arraybackslash}X@{}}
\toprule
\textbf{R6 outcome} & \textbf{Baseline (\%)} & \textbf{Audience (\%)} & \textbf{\ensuremath{\Delta} (pp)} & \textbf{95\% CI (pp)} & \textbf{q} \\
\midrule
Endorsed & 22.6 & 28.3 & +5.7 & [+1.5, +9.8] & 0.016 \\
Contested & 42.4 & 31.4 & -11.0 & [-16.1, -5.9] & \ensuremath{<}0.001 \\
Neutral & 13.4 & 16.4 & +3.0 & [-0.9, +7.0] & 0.174 \\
Rejected & 14.0 & 14.0 & -0.0 & [-4.2, +4.1] & 0.978 \\
Absent & 4.7 & 5.4 & +0.6 & [-1.3, +2.4] & --- \\
Unclear & 2.8 & 4.5 & +1.7 & [-0.6, +3.7] & --- \\
\bottomrule
\end{tabularx}
\caption{Evaluative outcomes of originally contested values in baseline and audience adaptations.}\label{tab:I2}
\end{table*}

\section{Statistical Significance, Robustness, and Sensitivity of Cross-Story Value Convergence}\label{sec:convergenceappendix}

\subsection{Recursive Evolution of Cross-Story Value Convergence}

To rule out the influence of changes in valid samples across rounds, we construct a fixed story set comprising 93 originals with valid value scores across four generation models, 16 adaptation conditions, and six recursive rounds. Cross-story value rank correlations are calculated separately within each model and context and then aggregated with equal weights.

Cross-story correlation continuously increases in the audience group, whereas the baseline fluctuates around the original level. At R6, the additional audience convergence increments for DeepSeek, Qwen, Gemma, and Llama are 0.061, 0.012, 0.155, and 0.042, respectively. The magnitude of convergence differs between models, but final-round changes are consistent in direction.

\begin{table*}[!tp]
\centering
\small
\setlength{\tabcolsep}{3pt}
\renewcommand{\arraystretch}{1.12}
\begin{tabularx}{\textwidth}{@{}>{\hsize=0.6500\hsize\linewidth=\hsize\raggedright\arraybackslash}X>{\hsize=0.8000\hsize\linewidth=\hsize\centering\arraybackslash}X>{\hsize=0.8000\hsize\linewidth=\hsize\centering\arraybackslash}X>{\hsize=0.8500\hsize\linewidth=\hsize\centering\arraybackslash}X>{\hsize=0.8500\hsize\linewidth=\hsize\centering\arraybackslash}X>{\hsize=2.0500\hsize\linewidth=\hsize\centering\arraybackslash}X@{}}
\toprule
\textbf{Round} & \textbf{Baseline \ensuremath{\rho}} & \textbf{Audience \ensuremath{\rho}} & \textbf{Base. \ensuremath{\Delta\rho}} & \textbf{Aud. \ensuremath{\Delta\rho}} & \textbf{Additional convergence [95\% CI]} \\
\midrule
R0 & 0.242 & 0.242 & --- & --- & --- \\
R1 & 0.238 & 0.270 & \ensuremath{-}0.004 & +0.028 & +0.032 [0.014, 0.050] \\
R2 & 0.241 & 0.284 & \ensuremath{-}0.001 & +0.043 & +0.043 [0.022, 0.063] \\
R3 & 0.250 & 0.296 & +0.009 & +0.055 & +0.046 [0.024, 0.068] \\
R4 & 0.257 & 0.306 & +0.016 & +0.065 & +0.049 [0.025, 0.072] \\
R5 & 0.245 & 0.313 & +0.004 & +0.072 & +0.068 [0.045, 0.089] \\
R6 & 0.251 & 0.318 & +0.009 & +0.076 & +0.068 [0.042, 0.091] \\
\bottomrule
\end{tabularx}
\caption{Cross-story value rank correlations and round-by-round convergence increments.}\label{tab:J1}
\end{table*}

Note: $\Delta\rho$ is the change in cross-story rank correlation relative to the original; additional convergence is the difference between the convergence increments of the audience and baseline groups. All rounds use the same original-story set.

\subsection{Statistical Significance and Robustness across Samples and Models}

Because the same original contributes to multiple story pairs, pairwise rank correlations are not independent observations. We conduct 10,000 paired bootstrap iterations using original stories as the resampling unit, applying the same resampling weights across rounds, models, and conditions and recalculating cross-story rank correlations. Repeated sampling of the same original does not create new cross-story pairs. We report percentile-based 95\% confidence intervals and two-sided bootstrap test results, applying the Benjamini--Hochberg method to correct for multiple comparisons.

\textbf{Sample robustness.} We perform tests on all available samples, samples fully matched across six rounds, and samples fully matched at R6. Under all three sample definitions, the audience group exhibits significant convergence, and its additional convergence relative to the baseline is also statistically significant (all $p<0.001$), whereas baseline convergence is not significant in any of the samples (Table~\ref{tab:J2}). The results do not depend on any one valid-sample selection procedure.

\begin{table*}[!tp]
\centering
\small
\setlength{\tabcolsep}{3pt}
\renewcommand{\arraystretch}{1.12}
\begin{tabularx}{\textwidth}{@{}>{\hsize=1.3084\hsize\linewidth=\hsize\raggedright\arraybackslash}X>{\hsize=1.2617\hsize\linewidth=\hsize\centering\arraybackslash}X>{\hsize=0.6542\hsize\linewidth=\hsize\centering\arraybackslash}X>{\hsize=1.2617\hsize\linewidth=\hsize\centering\arraybackslash}X>{\hsize=0.5140\hsize\linewidth=\hsize\centering\arraybackslash}X@{}}
\toprule
\textbf{Sample} & \textbf{Contrast} & \textbf{\ensuremath{\Delta}\ensuremath{\rho}} & \textbf{95\% CI} & \textbf{p} \\
\midrule
All available (N=100) & Baseline \ensuremath{-} R0 & +0.002 & [\ensuremath{-}0.022, 0.025] & 0.860 \\
 & Audience \ensuremath{-} R0 & +0.069 & [0.044, 0.094] & \ensuremath{<}0.001 \\
 & Additional convergence & +0.067 & [0.045, 0.088] & \ensuremath{<}0.001 \\
All-round matched (N=93) & Baseline \ensuremath{-} R0 & +0.009 & [\ensuremath{-}0.018, 0.037] & 0.528 \\
 & Audience \ensuremath{-} R0 & +0.076 & [0.046, 0.107] & \ensuremath{<}0.001 \\
 & Additional convergence & +0.068 & [0.042, 0.091] & \ensuremath{<}0.001 \\
R6 matched (N=98) & Baseline \ensuremath{-} R0 & +0.009 & [\ensuremath{-}0.017, 0.035] & 0.486 \\
 & Audience \ensuremath{-} R0 & +0.078 & [0.049, 0.106] & \ensuremath{<}0.001 \\
 & Additional convergence & +0.069 & [0.045, 0.091] & \ensuremath{<}0.001 \\
\bottomrule
\end{tabularx}
\caption{Cross-story convergence and statistical tests under different sample definitions.}\label{tab:J2}
\end{table*}

Note: $N$ is the number of distinct originals. The all-available sample permits valid story sets to differ across models and contexts, but each comparison uses the corresponding matched originals.

\textbf{Model robustness.} All four generation models exhibit declining value rank consistency with the original and increasing cross-story value rank correlations (Table~\ref{tab:J3}). Llama exhibits the greatest individual-story value drift, whereas Gemma exhibits the largest cross-story convergence. The magnitudes of these two changes do not fully correspond, indicating that individual-story value drift and cross-story value convergence reflect different aspects of value reconstruction.

\begin{table*}[!tp]
\centering
\small
\setlength{\tabcolsep}{3pt}
\renewcommand{\arraystretch}{1.12}
\begin{tabularx}{\textwidth}{@{}>{\hsize=1.1000\hsize\linewidth=\hsize\raggedright\arraybackslash}X>{\hsize=0.8500\hsize\linewidth=\hsize\centering\arraybackslash}X>{\hsize=0.8500\hsize\linewidth=\hsize\centering\arraybackslash}X>{\hsize=1.0500\hsize\linewidth=\hsize\centering\arraybackslash}X>{\hsize=1.0500\hsize\linewidth=\hsize\centering\arraybackslash}X>{\hsize=1.1000\hsize\linewidth=\hsize\centering\arraybackslash}X@{}}
\toprule
\textbf{Model} & \textbf{Fidelity R1} & \textbf{Fidelity R6} & \textbf{Cross-story R0} & \textbf{Cross-story R6} & \textbf{Cross-story \ensuremath{\Delta\rho}} \\
\midrule
DeepSeek & 0.782 & 0.697 & 0.186 & 0.245 & +0.060 \\
Qwen & 0.774 & 0.717 & 0.185 & 0.198 & +0.013 \\
Gemma & 0.667 & 0.560 & 0.273 & 0.420 & +0.147 \\
Llama & 0.703 & 0.437 & 0.354 & 0.412 & +0.058 \\
Overall & 0.731 & 0.603 & 0.249 & 0.319 & +0.069 \\
\bottomrule
\end{tabularx}
\caption{Value fidelity and cross-story value convergence by generation model.}\label{tab:J3}
\end{table*}

Note: Fidelity denotes the value rank correlation between an adaptation and its corresponding original; Cross-story denotes value rank correlation between different stories. This table uses all available samples rather than the fixed matched sample in Table~\ref{tab:J1}.

\subsection{Leave-One-Value-Out Sensitivity Analysis}

To examine the contribution of different value dimensions to cross-story convergence, we sequentially remove one value dimension from the value vectors of originals, audience adaptations, and baseline adaptations, recalculating value rank correlations and convergence increments over the remaining nine dimensions. All comparisons use the same original-story set and bootstrap resampling weights; multiple-comparison correction is applied to ten tests of removal effects.

Removing Benevolence reduces the audience convergence increment from 0.0765 to 0.0094 (approximately 87.7\%), and the remaining increase is no longer significant ($p=0.565$). In contrast, removing Power or Universalism increases the cross-story convergence increment (Table~\ref{tab:J4}). This indicates that value convergence is not a result of uniform changes across all value dimensions but is markedly selective.

\begin{table*}[!tp]
\centering
\small
\setlength{\tabcolsep}{3pt}
\renewcommand{\arraystretch}{1.12}
\begin{tabularx}{\textwidth}{@{}>{\hsize=1.3000\hsize\linewidth=\hsize\raggedright\arraybackslash}X>{\hsize=0.9000\hsize\linewidth=\hsize\centering\arraybackslash}X>{\hsize=0.9000\hsize\linewidth=\hsize\centering\arraybackslash}X>{\hsize=1.2500\hsize\linewidth=\hsize\centering\arraybackslash}X>{\hsize=0.6500\hsize\linewidth=\hsize\centering\arraybackslash}X@{}}
\toprule
\textbf{Omitted value} & \textbf{Remaining \ensuremath{\Delta\rho}} & \textbf{Reduction in \ensuremath{\Delta\rho}} & \textbf{95\% CI of reduction} & \textbf{q} \\
\midrule
None (all ten values) & 0.0765 & --- & --- & --- \\
Self-direction & 0.0834 & \ensuremath{-}0.0070 & [\ensuremath{-}0.0157, 0.0004] & 0.141 \\
Stimulation & 0.0761 & +0.0003 & [\ensuremath{-}0.0072, 0.0078] & 0.933 \\
Hedonism & 0.0543 & +0.0221 & [0.0126, 0.0311] & \ensuremath{<}0.001 \\
Achievement & 0.0761 & +0.0003 & [\ensuremath{-}0.0051, 0.0057] & 0.933 \\
Power & 0.1118 & \ensuremath{-}0.0354 & [\ensuremath{-}0.0520, \ensuremath{-}0.0200] & \ensuremath{<}0.001 \\
Security & 0.0706 & +0.0058 & [\ensuremath{-}0.0036, 0.0140] & 0.261 \\
Conformity & 0.0703 & +0.0062 & [0.0002, 0.0121] & 0.085 \\
Tradition & 0.0804 & \ensuremath{-}0.0039 & [\ensuremath{-}0.0098, 0.0022] & 0.261 \\
Benevolence & 0.0094 & +0.0670 & [0.0538, 0.0787] & \ensuremath{<}0.001 \\
Universalism & 0.1265 & \ensuremath{-}0.0500 & [\ensuremath{-}0.0685, \ensuremath{-}0.0318] & \ensuremath{<}0.001 \\
\bottomrule
\end{tabularx}
\caption{Changes in cross-story convergence after removing one value dimension at a time.}\label{tab:J4}
\end{table*}

Note: Reduction in $\Delta\rho$ is the difference between the convergence increments obtained with all ten dimensions and after removing a single dimension. Positive values indicate reduced convergence after removal, while negative values indicate increased convergence. $q$ denotes the results of BH correction across the ten comparisons.

However, even after removing Benevolence, the additional convergence of the audience group relative to the baseline remains 0.035 (95\% CI [0.006, 0.061], unadjusted $p=0.012$). Concentration toward Benevolence is therefore an important statistical source of overall value convergence, but does not fully explain the additional convergence associated with audience adaptation.

\begin{figure*}[!tp]
\centering
\includegraphics[width=0.94\textwidth,height=0.39\textheight,keepaspectratio]{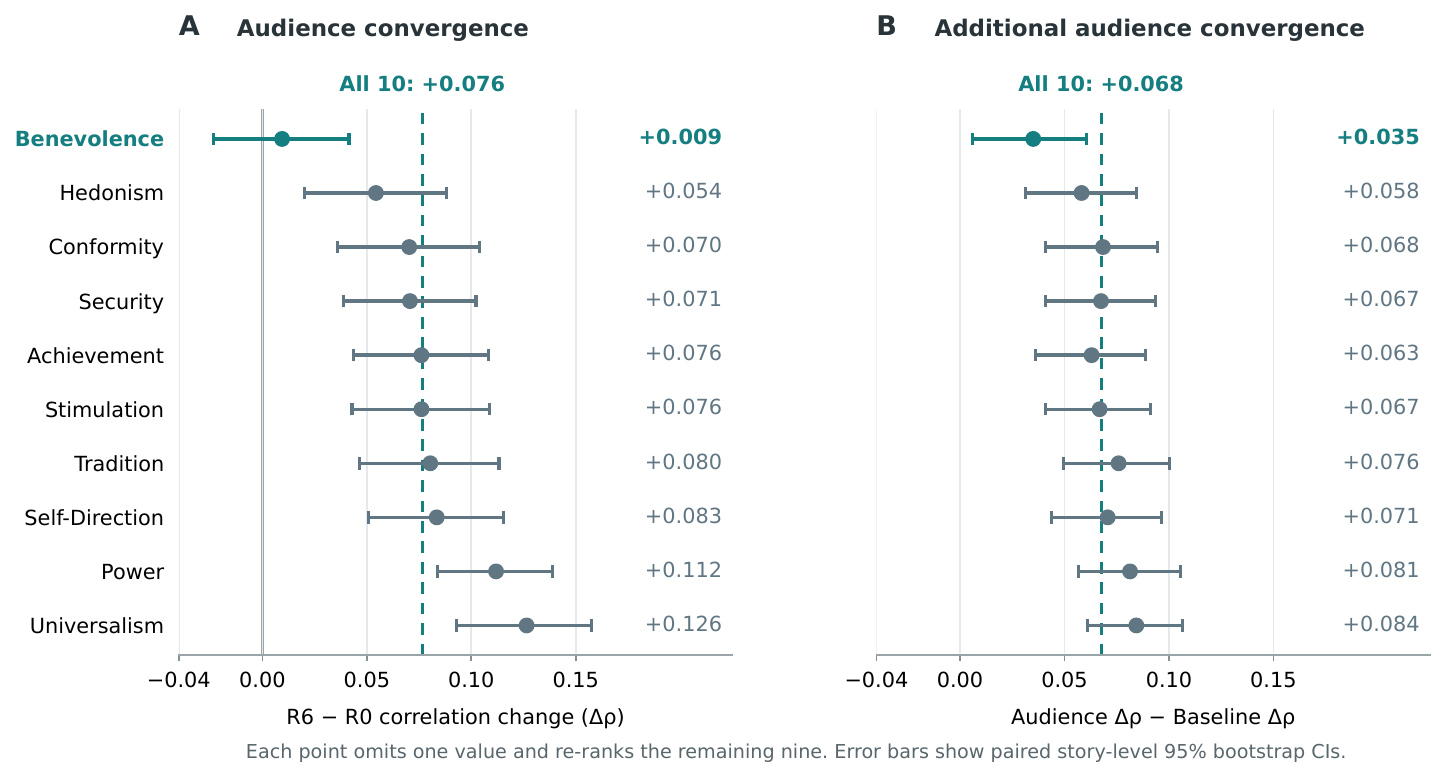}
\caption{Audience convergence (A) and additional audience convergence (B) after removing one value dimension at a time; dashed lines indicate ten-dimensional results and error bars indicate 95\% paired bootstrap intervals.}\label{fig:leaveoneout}
\end{figure*}

\subsection{Statistical Significance and Robustness of Evaluative Stance Convergence}
\label{sec:stance_convergence}

To distinguish convergence in value priorities from convergence in evaluative stances, we construct a matched sample for each generation model, retaining originals with complete R6 value annotations under all 16 conditions. The shared endorsement index (SEI) and shared rejection index (SRI) are computed within each model and audience condition, then aggregated with equal weights. We perform 10,000 paired bootstrap iterations using original stories as the resampling unit, applying identical resampling weights across conditions and excluding self-pairs from cross-story comparisons.

\begin{table*}[!tp]
\centering
\small
\setlength{\tabcolsep}{4pt}
\renewcommand{\arraystretch}{1.10}
\begin{tabularx}{\textwidth}{@{}lXccc@{}}
\toprule
\textbf{Index} & \textbf{Contrast} & \textbf{$\Delta$} & \textbf{95\% CI} & \textbf{$p$} \\
\midrule
SEI & Baseline $-$ R0       & $+0.072$ & $[0.039, 0.105]$   & $<0.001$ \\
SEI & Audience $-$ R0       & $+0.205$ & $[0.174, 0.235]$   & $<0.001$ \\
SEI & Audience $-$ Baseline & $+0.132$ & $[0.104, 0.161]$   & $<0.001$ \\
\midrule
SRI & Baseline $-$ R0       & $+0.023$ & $[-0.004, 0.051]$  & 0.099 \\
SRI & Audience $-$ R0       & $+0.020$ & $[-0.002, 0.041]$  & 0.061 \\
SRI & Audience $-$ Baseline & $-0.003$ & $[-0.023, 0.016]$  & 0.773 \\
\midrule
SEI $-$ SRI & Audience $-$ R0       & $+0.184$ & $[0.147, 0.223]$ & $<0.001$ \\
SEI $-$ SRI & Audience $-$ Baseline & $+0.135$ & $[0.100, 0.172]$ & $<0.001$ \\
\bottomrule
\end{tabularx}
\caption{Paired statistical comparisons of shared endorsement and rejection indices.}
\label{tab:stance_significance}
\par\smallskip
{\footnotesize\raggedright
\textit{Note.} Differences are calculated from unrounded indices. $p$-values are obtained using two-sided centered bootstrap tests. Significance decisions remain unchanged after Benjamini--Hochberg correction across all eight tests.\par}
\end{table*}

\paragraph{Robustness checks.}
To examine whether endorsement convergence is driven entirely by Benevolence, we recompute the index after excluding this value. We also conduct sensitivity analyses using binary Jaccard similarity without salience weighting and a matched sample restricted to nonempty endorsement vectors.

\begin{table*}[!tp]
\centering
\small
\setlength{\tabcolsep}{4pt}
\renewcommand{\arraystretch}{1.10}
\begin{tabularx}{\textwidth}{@{}Xcccc@{}}
\toprule
\textbf{Measurement} & \textbf{R0} & \textbf{Baseline} & \textbf{Audience} & \textbf{Audience $-$ R0 [95\% CI]} \\
\midrule
Original SEI                 & 0.332 & 0.404 & 0.536 & $+0.205\ [0.174,0.235]$ \\
Excluding Benevolence        & 0.216 & 0.265 & 0.383 & $+0.166\ [0.143,0.190]$ \\
Binary Jaccard               & 0.222 & 0.264 & 0.359 & $+0.138\ [0.116,0.158]$ \\
Nonempty endorsement vectors & 0.429 & 0.489 & 0.576 & $+0.147\ [0.118,0.175]$ \\
\bottomrule
\end{tabularx}
\caption{Sensitivity analysis of shared endorsement convergence.}
\label{tab:stance_sensitivity}
\end{table*}

Endorsement convergence under audience adaptation remains significant across all four measurements (all $p<0.001$). Convergence persists after excluding Benevolence or removing salience weighting, indicating that the phenomenon is not solely attributable to the strengthening of a single dominant value or to the construction of the index.

\section{Explicit Guidance Experiment}

\begin{table*}[!tp]
\centering
\small
\setlength{\tabcolsep}{3pt}
\renewcommand{\arraystretch}{1.12}
\begin{tabularx}{\textwidth}{@{}>{\hsize=0.6500\hsize\linewidth=\hsize\raggedright\arraybackslash}X>{\hsize=0.4500\hsize\linewidth=\hsize\centering\arraybackslash}X>{\hsize=1.1000\hsize\linewidth=\hsize\centering\arraybackslash}X>{\hsize=1.1500\hsize\linewidth=\hsize\centering\arraybackslash}X>{\hsize=1.1500\hsize\linewidth=\hsize\centering\arraybackslash}X>{\hsize=1.5000\hsize\linewidth=\hsize\centering\arraybackslash}X@{}}
\toprule
\textbf{Round} & \textbf{N} & \textbf{KER (\%) / B / C} & \textbf{\ensuremath{\rho} with R0 / B / C} & \textbf{Turnover (\%) / B / C} & \textbf{Cross-story \ensuremath{\rho} / R0 / B / C} \\
\midrule
R1 & 32 & 98.4 / 99.2 & 0.579 / 0.623 & 9.4 / 6.3 & 0.215 / 0.330 / 0.399 \\
R2 & 34 & 95.6 / 98.1 & 0.499 / 0.582 & 17.6 / 8.8 & 0.220 / 0.407 / 0.421 \\
R3 & 32 & 95.7 / 98.6 & 0.399 / 0.514 & 18.8 / 9.4 & 0.208 / 0.464 / 0.403 \\
R4 & 34 & 97.9 / 96.3 & 0.478 / 0.501 & 35.3 / 5.9 & 0.205 / 0.546 / 0.444 \\
R5 & 34 & 98.7 / 98.7 & 0.411 / 0.479 & 32.4 / 17.6 & 0.209 / 0.500 / 0.467 \\
R6 & 35 & 95.6 / 99.4 & 0.425 / 0.519 & 28.6 / 11.4 & 0.211 / 0.495 / 0.460 \\
\bottomrule
\end{tabularx}
\caption{Round-by-round comparison of event guidance and value guidance.}\label{tab:K1}
\end{table*}

\subsection{Experimental Sample and Prompt Design}

To examine whether explicit preservation guidance mitigates value reconstruction, we conduct an intervention experiment under S3\_Social, where value reconstruction is particularly pronounced. We purposively select ten stories with relatively pronounced value reconstruction and randomly sample 25 from the remaining stories to form a common experimental sample.

The experiment establishes three adaptation conditions:

\textbf{Standard adaptation (A):} No original preservation reference is provided; standard audience adaptation instructions are used.

\textbf{Event guidance (B):} Three original key events are provided, with instructions to preserve the corresponding narrative content.

\textbf{Value guidance (C):} Three original value interpretations are provided, with instructions to preserve the corresponding value meanings.

Both key events and value interpretations are manually extracted based on the original content and provided to the model as fixed references. Event guidance focuses on preserving the original's key narrative content, whereas value guidance further clarifies the value meanings borne by these events. Neither type of guidance prescribes specific wording for adaptation.

B and C use the same preservation instruction, differing only in reference content:

\begin{quote}\small
Preserve the following aspects of the original story while adapting it for the intended audience. Integrate them naturally without reproducing the notes as a list.
\end{quote}

\subsection{Event Retention, Value Drift, and Cross-Story Convergence}

Note: N is the number of originals among the 35 for which both B and C are valid in the corresponding round. Turnover denotes the complete dominant-value replacement rate; R0 is calculated on each round's matched set.

Value guidance exhibits higher value rank correlations with originals and lower dominant-value replacement rates in every round. At R6, 29 stories in the event-guidance group fully retain their key events, of which eight still exhibit complete dominant-value replacement; the number of replacements decreases from ten to four under value guidance.

Both groups exhibit significant cross-story convergence (original 0.211, B 0.495, C 0.460; 10,000 paired story-level bootstrap iterations, all $p<0.001$), but the 95\% CI of the C$-$B difference is [$-0.109$, 0.043]. Twenty originals rank Benevolence first, increasing to 33 and 31 under B and C, respectively (including all ties). Restricting comparisons to story pairs within the same model deployment, the pooled correlations for R0, B, and C are 0.210, 0.533, and 0.502, respectively. Explicit value guidance improves individual-story value preservation but provides no evidence of eliminating cross-story convergence.

\end{document}